\documentclass[11pt, a4paper]{mini}

\usepackage{lmodern}
\usepackage[numbers,sort&compress]{natbib}
\usepackage{float}     
\usepackage{placeins}  
\usepackage{wrapfig}   
\makeatletter
\newcommand{\wrapclear}{\par
  \ifnum\c@WF@wrappedlines>\@ne \vspace{\numexpr\c@WF@wrappedlines-1\relax\baselineskip}\fi
  \WFclear}
\makeatother
\usepackage{algorithm}      
\usepackage{algpseudocode}
\algrenewcommand\algorithmicrequire{\textbf{Input:}}
\usepackage{bm}

\theoremstyle{definition}
\newtheorem{definition}{Definition}[section]
\theoremstyle{plain}
\newtheorem{proposition}{Proposition}[section]
\newtheorem{corollary}{Corollary}[section]

\theoremstyle{remark}

\newcommand{\sg}{\operatorname{sg}}

\usepackage[capitalize]{cleveref}  
\crefname{section}{Sec.}{Secs.}\Crefname{section}{Section}{Sections}
\crefname{table}{Tab.}{Tabs.}\Crefname{table}{Table}{Tables}
\crefname{appendix}{Sec.}{Secs.}\Crefname{appendix}{Section}{Sections}
\crefname{subappendix}{Sec.}{Secs.}\Crefname{subappendix}{Section}{Sections}
\crefname{algorithm}{Alg.}{Algs.}\Crefname{algorithm}{Algorithm}{Algorithms}
\crefname{definition}{Definition}{Definitions}\Crefname{definition}{Definition}{Definitions}
\crefname{proposition}{Proposition}{Propositions}\Crefname{proposition}{Proposition}{Propositions}
\crefname{corollary}{Corollary}{Corollaries}\Crefname{corollary}{Corollary}{Corollaries}
\crefname{lemma}{Lemma}{Lemmas}\Crefname{lemma}{Lemma}{Lemmas}
\crefname{remark}{Remark}{Remarks}\Crefname{remark}{Remark}{Remarks}

\newcommand{\nGapRRG}{3.05}
\newcommand{\nGapVQA}{0.64}
\newcommand{\nGapOffkd}{1.71}

\newcommand{\nAdvFresh}{-3.49}
\newcommand{\nAdvRepeat}{-0.39}

\newcommand{\nLoopFrom}{5}
\newcommand{\nLoopTo}{16}

\newcommand{\nWallMmed}{2.1}
\newcommand{\nWallChord}{1.9}
\newcommand{\nWallOpd}{1.8}
\newcommand{\nWallGkd}{2.6}

\newcommand{\nSfiveMmed}{0.931}

\newcommand{\nIuMmed}{1.950}

\newcommand{\nSfiveChord}{0.913}

\newcommand{\nIuChord}{1.702}

\newcommand{\nSfiveGkd}{0.919}

\newcommand{\nSfiveOffkd}{0.841}

\newcommand{\nSfiveOpd}{0.726}

\newcommand{\nSfiveSft}{0.818}

\newcommand{\nSpeedMmedMax}{0.07}

\newcommand{\nSpeedChordLo}{0.12}
\newcommand{\nSpeedChordHi}{0.19}

\newcommand{\nMuLateSfive}{0.16}

\newcommand{\nSsixMmed}{0.920}

\newcommand{\nSsixGkd}{0.847}

\newcommand{\nSnineMmed}{0.916}

\newcommand{\nSnineIuMmed}{1.939}

\newcommand{\nSninePmcMmed}{49.8}

\newcommand{\nSnineMxpMmed}{19.9}

\newcommand{\nSnineMmmuMmed}{48.3}

\newcommand{\nSnineOpd}{0.505}

\newcommand{\nSnineIuOpd}{0.595}

\newcommand{\nSnineTruncOpd}{100.0}

\newcommand{\nSninePmcOpd}{48.1}

\newcommand{\nSnineMxpOpd}{17.2}

\newcommand{\nSnineMmmuOpd}{44.6}

\newcommand{\nSnineGkd}{0.855}

\newcommand{\nSnineIuGkd}{1.962}

\newcommand{\nSninePmcGkd}{47.2}

\newcommand{\nSnineMxpGkd}{17.3}

\newcommand{\nSnineMmmuGkd}{44.4}

\newcommand{\nSnineChord}{0.901}

\newcommand{\nSnineIuChord}{1.724}

\newcommand{\nSninePmcChord}{48.9}

\newcommand{\nSnineMxpChord}{20.6}

\newcommand{\nSnineMmmuChord}{43.9}

\newcommand{\nSnineTwo}{0.853}

\newcommand{\nSnineIuTwo}{1.935}

\newcommand{\nSninePmcTwo}{47.2}

\newcommand{\nSnineMxpTwo}{18.7}

\newcommand{\nSnineMmmuTwo}{43.9}

\newcommand{\nSnineOffkd}{0.784}

\newcommand{\nSnineIuOffkd}{1.712}

\newcommand{\nSninePmcOffkd}{45.9}

\newcommand{\nSnineMxpOffkd}{18.0}

\newcommand{\nSnineMmmuOffkd}{42.4}

\newcommand{\nSnineStart}{0.570}

\newcommand{\nSnineTruncStart}{27.0}

\newcommand{\nSninePmcStart}{48.3}

\newcommand{\nSnineMxpStart}{19.3}

\newcommand{\nSnineMmmuStart}{44.9}

\newcommand{\nSnineMinGapTwo}{0.018}

\newcommand{\nSnineOpdLoopLo}{10}
\newcommand{\nSnineOpdLoopHi}{11}
\newcommand{\nGapSnineNew}{3.05}
\newcommand{\nGapSnineOld}{0.44}

\newcommand{\nGapQoq}{1.07}
\newcommand{\nGapGen}{0.79}

\newcommand{\nQoqMaxClip}{4.7}
\newcommand{\nQoqOpd}{0.675}
\newcommand{\nQoqTeacher}{0.675}
\newcommand{\nBaseRcq}{0.548}
\newcommand{\nUnirgTeacher}{1.278}
\newcommand{\nGapOpdHundred}{1.94}
\newcommand{\nRepOpdHundred}{41\%}
\newcommand{\nGapOpdLast}{1.41}
\newcommand{\nGapSoneFarLo}{2.92}
\newcommand{\nGapSoneFarHi}{3.59}

\newcommand{\nGapSoneOpdHi}{0.27}
\newcommand{\nRepSoneOpd}{0.0\%}
\newcommand{\nSoneOpdMaxClip}{34\%}
\newcommand{\nSoneMmed}{95.98}

\newcommand{\nSoneOpdLo}{94.07}
\newcommand{\nSoneOpdHi}{97.12}
\newcommand{\nSoneOpd}{95.48}
\newcommand{\nSoneOffkd}{94.28}

\newcommand{\nSoneMuLowLo}{17}
\newcommand{\nSoneMuLowHi}{20}
\newcommand{\nSoneMuZeroLo}{19}
\newcommand{\nSoneMuZeroHi}{24}
\newcommand{\nGapSsixVqaHi}{0.48}
\newcommand{\nGkdGapEarly}{2.05}
\newcommand{\nGkdGapLateLo}{4.23}
\newcommand{\nGkdGapLateHi}{4.47}
\newcommand{\nGkdUnfinLate}{52\%}
\newcommand{\nGkdRepLate}{0.4\%}
\newcommand{\nGkdGreedyLo}{0.97}
\newcommand{\nGkdGreedyHi}{1.12}
\newcommand{\nGkdSTwoGap}{0.46}
\newcommand{\nOpdSTwoGap}{0.44}
\newcommand{\nGkdSTwoUnfin}{50\%}
\newcommand{\nOpdSTwoUnfin}{8\%}
\newcommand{\nGapMmedLo}{1.14}
\newcommand{\nGapMmedHi}{1.30}
\newcommand{\nMmedFinMin}{99\%}

\newcommand{\nAtlasN}{17}
\newcommand{\nAtlasEviMax}{0.52}
\newcommand{\nAtlasGeneralHi}{1.07}
\newcommand{\nGapNvr}{2.04}
\newcommand{\nNvrTeacher}{0.490}
\newcommand{\nNvrBase}{0.613}
\newcommand{\nSTwoOpdMaxClip}{22\%}
\newcommand{\nSTwoOffkdPmc}{46.1}
\newcommand{\nSTwoBasePmc}{46.3}
\newcommand{\nMuMeanSfive}{0.27}
\newcommand{\nOpdLoop}{24}
\newcommand{\nConstmuLoop}{10--12}
\newcommand{\nOpdLoopRange}{12--24}

\newcommand{\nMuLowLo}{51}
\newcommand{\nMuLowHi}{55}

\newcommand{\nLoFiveMuLate}{0.29}
\newcommand{\nMmedMuLate}{0.13}
\newcommand{\nLoFifteenZero}{68}
\newcommand{\nLoFifteenDrop}{0.017}

\newcommand{\nNoemaD}{+0.010}
\newcommand{\nNoemaIuD}{-0.024}

\newcommand{\nCosHundredD}{-0.007}

\newcommand{\nNoemaJit}{0.048}
\newcommand{\nMmedJit}{0.006}

\newcommand{\nKlMuMean}{0.40}

\newcommand{\nKlmMuMean}{0.28}
\newcommand{\nNoemaMuLow}{26--29}

\newcommand{\nSsixMuLow}{50--83}
\newcommand{\nSnineMuLow}{71--79}
\newcommand{\nCosFiftyTruncMax}{29}
\newcommand{\nKlmTau}{1.44}
\newcommand{\nKlmTruncMax}{11}
\newcommand{\nDapoLoop}{80}
\newcommand{\nRpLoop}{171}
\newcommand{\nLrLoop}{42}
\newcommand{\nLrOpd}{0.774}
\newcommand{\nKlLoop}{22}
\newcommand{\nKlOpd}{0.823}

\newcommand{\nBFourMmed}{0.934}
\newcommand{\nBFourGkd}{0.923}

\newcommand{\nBFourWallMmed}{1.1}
\newcommand{\nBFourWallGkd}{1.9}

\newcommand{\nBFourOpdLoopLo}{14}
\newcommand{\nBFourOpdLoopHi}{16}
\newcommand{\nBFourOpdN}{3}

\newcommand{\nBFourPhi}{0.746}

\newcommand{\nBFourPhiLoopLo}{5}
\newcommand{\nBFourPhiLoopHi}{11}
\newcommand{\nRklStart}{3.6}
\newcommand{\nRklMin}{0.65}

\newcommand{\nOpdFiftyRep}{62\%}

\newcommand{\nRescStart}{0.634}
\newcommand{\nRescOpd}{0.732}
\newcommand{\nRescFresh}{0.878}
\newcommand{\nRescAll}{0.877}
\newcommand{\nRescBase}{0.874}

\newcommand{\nRescFreshOpdDLo}{+0.063}
\newcommand{\nRescFreshOpdDHi}{+0.199}

\newcommand{\nRescFreshAllD}{+0.001}
\newcommand{\nRescFreshAllDLo}{-0.059}
\newcommand{\nRescFreshAllDHi}{+0.063}

\newcommand{\nRescIuFresh}{1.853}
\newcommand{\nRescIuAll}{1.881}
\newcommand{\nRescIuBase}{1.922}
\newcommand{\nRescIuOpd}{1.750}

\newcommand{\nRescAllMuOne}{0.20/0.68/1.00}
\newcommand{\nRescAllMuNine}{19/10/1}

\newcommand{\nChordAuth}{0.897}

\newcommand{\nChordAuthVerdict}{one win and two losses}
\newcommand{\nChordAuthIu}{1.710}

\newcommand{\nChordAuthIuVerdict}{one win, one tie and one undetermined}
\newcommand{\nChordAuthLo}{0.783}
\newcommand{\nChordAuthMid}{0.948}
\newcommand{\nChordAuthHi}{0.960}
\newcommand{\nChordAuthTruncMax}{32\%}
\newcommand{\nChordAuthTruncRest}{0.4\%}

\newcommand{\nSsixCos}{0.898}
\newcommand{\nSsixCosD}{+0.022}
\newcommand{\nSsixCosVerdict}{two wins and one tie}

\newcommand{\nSsixCosIuD}{-0.003}
\newcommand{\nSsixCosIuVerdict}{two ties and one undetermined}
\newcommand{\nSnineCos}{0.896}
\newcommand{\nSnineCosD}{+0.020}
\newcommand{\nSnineCosVerdict}{one win and two ties}

\newcommand{\nSnineCosIuD}{+0.069}
\newcommand{\nSnineCosIuVerdict}{one win, one loss and one undetermined}
\newcommand{\nSsixCosPmcD}{+1.6}
\newcommand{\nSsixCosMxpD}{+0.6}
\newcommand{\nSsixCosMmmuD}{+0.2}
\newcommand{\nSnineCosPmcD}{+0.9}
\newcommand{\nSnineCosMxpD}{-1.0}
\newcommand{\nSnineCosMmmuD}{+0.7}
\newcommand{\nDoseGapFifty}{2.31}
\newcommand{\nDoseLoopFifty}{4}
\newcommand{\nDoseGapHundred}{1.90}
\newcommand{\nDoseLoopHundred}{0}
\newcommand{\nDoseLoopBase}{24}
\newcommand{\nRescIuVerdict}{two wins and one undetermined}

\newcommand{\nTauTwoPeak}{9\%}

\newcommand{\titlebreak}{ }
\renewcommand{\titlefont}{\color{BrandPrimary}\normalfont\bfseries\fontsize{20}{25}\selectfont
  \rightskip=-24pt plus 1fil\def\titlebreak{\\}}

\renewcommand\Affilfont{\normalfont\fontsize{9.5}{13}\selectfont}

\makeatletter
\g@addto@macro\ps@firststyle{\fancyhead[L]{\raisebox{\dimexpr 13pt-\dp\strutbox\relax}[0pt][0pt]{%
  \includegraphics[height=30pt]{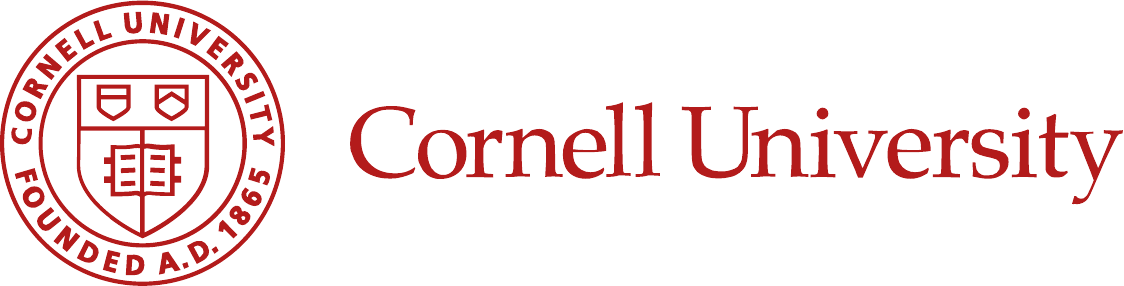}}}}
\g@addto@macro\ps@firststyle{%
  \fancyfoot[L]{\footerfont\itshape\textsuperscript{*}\,Equal contribution}%
  \fancyfoot[R]{\footerfont\itshape Contact author: \the\correspondingauthor}}
\makeatother

\begin{document}

\title{AdaOPD: Mitigating Language-Style Gap in\titlebreak On-Policy Distillation for Medical VLM Post-Training}

\author[1,2,*]{Cheng~Wan}
\author[1,2,*]{Chenjun~Li}
\author[1,3,*]{Haomiao~Chen}
\author[1,3]{Rachit~Saluja}
\author[1,3]{\authorcr Fengbei~Liu}   
\author[1,2]{Johannes~C.~Paetzold}
\author[1,2]{Qingyu~Zhao}

\affil[1]{Cornell University}
\affil[2]{Weill Cornell Medicine}
\affil[3]{Cornell Tech}

\correspondingauthor={Cheng Wan - cw2222@cornell.edu}

\begingroup
\setlength{\parskip}{0pt}
\maketitle
\begin{abstract}
Distilling specialist medical vision-language models (VLMs) offers a way to transfer skills such as radiology report generation and visual question answering (VQA) into a single compact model. On-policy distillation (OPD) gives the student token-level feedback on the student's own responses. For a specialist teacher, this feedback mixes the effect of visual evidence with a mismatch in the writing style between the student and teacher. When distilling a radiology report generator into a small general-purpose VLM, standard OPD collapses into repetition within a few steps and produces lower-quality reports than offline distillation. A student may describe the same finding using terminology or phrasing that the specialist assigns low probability to. To measure how much the teacher's feedback depends on the image, we score the same student-generated tokens with and without the image. The change in the teacher's score measures the image's contribution, while the difference that remains under image-free teacher scoring defines the \emph{language-style gap}. For the report teacher this distance is \nGapRRG{} nats per token and dominates the signal. With such a gap, repeating earlier text results in smaller penalties, and the OPD loss falls even when the report degenerates. We propose \textbf{AdaOPD}, which adaptively weights OPD and supervised fine-tuning (SFT) on teacher outputs. One additional image-free teacher pass estimates the language-style gap on student rollouts.  AdaOPD gives supervised training on teacher-generated reports more weight when the gap is large and shifts weight toward OPD as the gap narrows. On chest X-ray report generation, AdaOPD achieves the best $1/\mathrm{RadCliQ}$ on MIMIC-CXR and IU X-ray among evaluated methods, including standard OPD, GKD, offline distillation, and fixed-schedule mixtures. In joint training for radiology report generation and VQA, AdaOPD uses only the report teacher's outputs for SFT and achieves the highest report score among evaluated methods while preserving VQA accuracy. It also adds report generation capability to a VQA-trained student in a setting where standard OPD collapses.
\par\vspace{0.3em}\noindent\textbf{Code:} \url{https://github.com/JornyWan/AdaOPD}
\end{abstract}

\endgroup
\suppressfloats[t]        
\begin{figure}[!htbp]
  \centering
  \includegraphics[width=\textwidth]{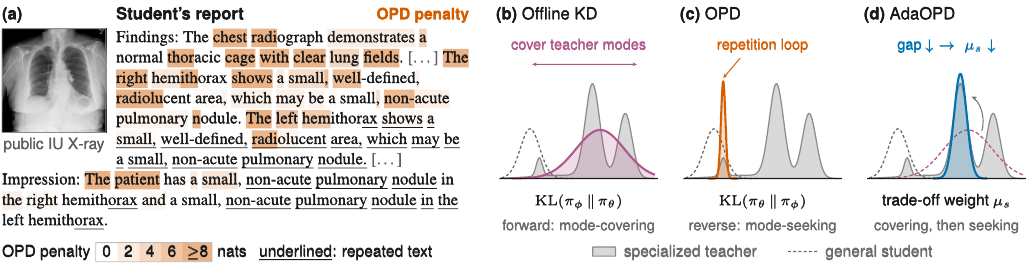}
  \caption{
    \textbf{Low penalties for repetition motivate SFT on teacher outputs.} (a) Excerpts from a student report for a public IU X-ray study. Orange shading shows the per-token OPD penalty, and underlining marks repeated text. Many repeated tokens receive little penalty, illustrating how a repetition loop can persist under OPD. (b--d) Schematics for a general-purpose student that cannot match
    the specialist teacher exactly. Gray shading shows the teacher distribution, and the dashed gray curve shows the initial student. (b) Forward-KL offline distillation with full-distribution targets illustrates mode covering. AdaOPD uses greedy teacher outputs for SFT.
    (c) Reverse-KL OPD can reinforce a repetition loop when the teacher predicts the next repetition. (d) The trade-off weight $\mu_s$ scales the loss on teacher-generated outputs. AdaOPD decreases this weight as the language gap narrows, shifting emphasis from SFT toward OPD.}
  \label{fig:teaser}
\end{figure}

\section{Introduction}
\label{sec:intro}
A medical imaging analysis system may need to generate a radiology report and answer targeted questions about the same study. These capabilities are often developed in separate specialist medical vision-language models (VLMs), with report generators trained to produce clinical findings and visual question answering (VQA) models trained to respond to specific questions~\cite{unirgcxr,bannur2024maira2,zambrano2025llavarad, lai2025medr1,mullappilly2026medixr1}. Distillation offers a way to transfer these complementary skills into a single compact VLM, reducing the need to serve a separate model for each task.  It also allows the student to learn from images outside the specialist's original training set. This is useful in chest radiography, where
datasets such as ChestX-ray8 and VinDr-CXR provide images and structured annotations, and paired free-text reports may be unavailable~\cite{wang2017chestx,nguyen2022vindr}. Given an image and a task prompt, the specialist can provide supervision in place of a reference report or a labeled answer.

For language models, a widely used method for such distillation is on-policy distillation (OPD)~\cite{agarwal2024gkd,tm2025opd,qwen3,ma2026mopd}: the specialist gives token-level feedback on responses the student generates itself. Prior work has used OPD to combine multiple teachers in a single student~\cite{ma2026mopd}.

However, while applying the same OPD recipe to distill UniRG-CXR~\cite{unirgcxr}, a state-of-the-art chest X-ray report generator, into a general-purpose VLM, every student training rollout runs into the length limit by step \nLoopFrom{}, mostly by repeating earlier text (\cref{fig:obs,fig:loopex}). After 300 steps, the resulting student performs below offline distillation on MIMIC-CXR (\cref{tab:s5}).

Radiology reports use specialized terminology and conventional phrasing. A general-purpose student can therefore describe the same finding in words that are different from what a specialized teacher would use, so the teacher assigns low probability to that wording and penalizes it. Once the student starts repeating a phrase, however, the next copy may be predictable from the text prefix alone. This raises the question of how much the OPD penalty depends on the teacher's direct analysis of the X-ray and how much
depends on the language style and wording, which can persist when the teacher sees only the text.

To disentangle these two aspects, we score the same student-generated tokens with and without the X-ray, holding the text prefix fixed. We call the change in the teacher's log-probability the \emph{visual evidence term} and the remaining difference between the image-conditioned student's log-probability and the image-free teacher's log-probability the \emph{language-style gap} (\cref{sec:gap}). The gap is \nGapRRG{} nats per fresh token for UniRG-CXR, compared with \nGapVQA{} for MediX-R1. The \emph{visual evidence term} is smaller in magnitude for both teachers. The gap is only \nGapGen{} for Qwen3-VL-8B, the general-purpose checkpoint from which UniRG-CXR was trained (\cref{fig:gap-probe}(a)), suggesting that report specialization widens the gap. With UniRG-CXR, fresh tokens incur substantially larger penalties than repeated tokens (mean advantages $\nAdvFresh$ and $\nAdvRepeat$, respectively). As a four-gram recurs, its mean advantage approaches zero (\cref{fig:gap-probe}(b)). This helps explain how the OPD loss can fall while the student's reports degenerate into repetition (\cref{fig:dyn}(b--c)).

When the language-style gap is large, OPD can lower its loss through repetition while the gap in generated text remains large. This suggests starting with supervised fine-tuning (SFT) on teacher-generated reports to narrow the gap, then shifting toward OPD to refine the student's own reports. This raises the question of when to make that transition. Prior work has studied fixed mixtures of offline and on-policy data~\cite{agarwal2024gkd} and scheduled weights on supervised demonstrations during on-policy training~\cite{zhang2025chord}. In our setting, the language-style gap starts at different levels across teachers and changes as the student learns. We therefore propose AdaOPD, which measures the gap on current student rollouts and uses it to set the trade-off weight $\mu_s$ between SFT on teacher outputs and OPD (\cref{sec:framework}). A large language-style gap gives more weight to imitation on teacher-generated reports. As the gap narrows, AdaOPD shifts weight from supervised imitation
toward OPD.

Our contributions are:
\begin{itemize}
  \item \textbf{Analysis of OPD collapse in medical VLMs.}
  We show that standard OPD can collapse into repetition when distilling a specialist chest X-ray report generator. By scoring the same student-generated tokens with and without the image, we decompose the OPD penalty into an image-dependent term and a residual language-style gap. With the report teacher, the gap dominates the penalty on fresh text, while repeated continuations incur much smaller penalties.
  \item \textbf{Adaptive weighting of SFT and OPD.} We propose AdaOPD, a framework that combines OPD on student rollouts with SFT on teacher-generated reports. AdaOPD measures the language-style gap at each training step and shifts weight from supervised imitation toward OPD as the gap narrows (\cref{sec:framework}).
\item \textbf{Evaluation across three distillation settings.} Across three seeds per method, AdaOPD achieves the highest $1/\mathrm{RadCliQ}$ among the evaluated methods on MIMIC-CXR (\nSfiveMmed{} versus \nSfiveOpd{} for standard OPD) and IU X-ray. In joint training with a report teacher and a VQA teacher, it achieves the best MIMIC-CXR report score and the highest accuracy on two of three VQA benchmarks. When added to a VQA-trained student, it improves report generation while preserving accuracy on all three VQA benchmarks.
\end{itemize}
\section{Related Work}
\label{sec:related}

\noindent\textbf{On-policy distillation.} Sequence-level knowledge distillation trains the student on teacher outputs (SeqKD~\cite{kim2016seqkd}). GKD~\cite{agarwal2024gkd} and MiniLLM~\cite{gu2024minillm} instead train on the student's own samples with token-level teacher feedback, which removes the train--test mismatch of imitation. The Qwen3 report~\cite{qwen3} found OPD stronger than RL at about a tenth of the GPU-hours, and Thinking Machines~\cite{tm2025opd} popularized the per-token reverse-KL policy-gradient form we use. MOPD~\cite{ma2026mopd} distills several domain teachers into one student by routing each prompt to its teacher, a stage that recent frontier models also use~\cite{mimo2026flash,nemotroncascade2,deepseekv4}. In these works the teachers share the student's post-training data or recipe, so teacher and student start out writing alike. We study specialist teachers trained on domain corpora such as radiology reports, whose register a general student does not share, and show that this language-style gap decides whether OPD's sampled-token signal is useful.

\noindent\textbf{Mixing imitation and on-policy training.} Imitating an expert and then learning on one's own samples is the classic remedy for compounding errors (DAgger~\cite{ross2011dagger}); in LLM post-training it appears as SFT before RL, or as both at once. LUFFY~\cite{yan2025luffy} adds off-policy expert traces to the on-policy rollouts of RL, SRFT~\cite{fu2025srft} weights the two objectives by the policy's entropy, and CHORD~\cite{zhang2025chord} mixes them with a weight that decays on a fixed schedule. In distillation, DistiLLM~\cite{ko2024distillm} trains on more of the student's own outputs whenever a validation loss rises, and speculative KD~\cite{xu2025skd} lets the teacher replace the student tokens it ranks low while the student samples. These methods mix by a schedule, by the policy's entropy or by a validation loss. AdaOPD mixes by the quantity that decides whether OPD's signal is useful: the language distance between student and teacher, measured at every step apart from what the image supports. The same measurement selects which teachers' outputs are used for SFT.

\noindent\textbf{Repetition.} Greedy decoding of language models degenerates into repetition~\cite{holtzman2020degeneration}, partly because likelihood training assigns too much probability to repeats~\cite{welleck2020unlikelihood}, and a repetition makes the next one more likely~\cite{xu2022breakloop}. We find the same self-reinforcement in the teacher's scores during OPD: once the student repeats, the teacher predicts the repetition, so under a large language-style gap repeating is what the teacher penalizes least.

\Needspace{3\baselineskip}
\noindent\textbf{Medical VLMs and report generation.} Chest X-ray report generators such as MAIRA-2~\cite{bannur2024maira2}, CheXagent~\cite{chen2024chexagent}, LLaVA-Rad~\cite{zambrano2025llavarad} and UniRG-CXR~\cite{unirgcxr} are trained on large report corpora and are compared on ReXrank~\cite{rexrank}; medical VQA models are increasingly post-trained with RL~\cite{lai2025medr1,pan2025medvlmr1,mullappilly2026medixr1}. Med-OPD~\cite{medopd} distills a larger general-purpose VLM into a medical student. We distill such specialists into a small general VLM, one teacher per task, and compare every method over three seeds.

\section{Method}
\label{sec:method}

\begin{figure*}[!htbp]
\centering
\includegraphics[width=\textwidth]{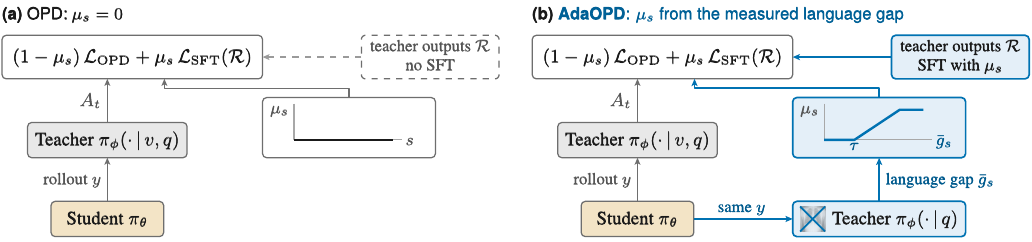}
\caption{\textbf{Method comparison: OPD and AdaOPD.} In both panels, the image-conditioned teacher scores the student's
rollout $y$ to compute the per-token OPD advantage $A_t$
(\cref{eq:adv}). (a) Standard OPD sets $\mu_s=0$ and uses no SFT. (b) AdaOPD scores the same rollout with the teacher once more, but without the image. It compares the image-free teacher's log-probabilities with the image-conditioned student's, averages the difference over fresh tokens, and smooths it across steps to obtain $\bar g_s$ (\cref{eq:split}). AdaOPD uses this gap to set the trade-off weight $\mu_s$ between OPD and SFT on the teacher outputs $\mathcal{R}$ (\cref{eq:musched}). SFT receives more weight when the gap is large, and its weight goes to zero when $\bar g_s \leq \tau$.}
\label{fig:method}
\end{figure*}

\subsection{Preliminaries}
\label{sec:opd}
We distill a frozen specialist teacher $\pi_\phi$ into a student VLM $\pi_\theta$ with the same tokenizer. A prompt $\mathbf{x}=(\mathbf{v},\mathbf{q})$ contains an image $\mathbf{v}$ and a text instruction $\mathbf{q}$. The student samples a response $\mathbf{y}\sim\pi_\theta(\cdot\mid\mathbf{x})$. At position $t$, let $\mathbf{c}_t=(\mathbf{q},\mathbf{y}_{<t})$ and write $\pi_\theta^t=\pi_\theta(\cdot\mid\mathbf{v},\mathbf{c}_t)$ and $\pi_\phi^t=\pi_\phi(\cdot\mid\mathbf{v},\mathbf{c}_t)$. We assume a finite vocabulary and positive teacher probabilities, both with and without the image.

The teacher scores each sampled token in one forward pass. For a candidate $y$, OPD uses the penalty and sampled-token advantage
\begin{equation}
\begin{aligned}
\ell_t(y)&=\log\pi_\theta^t(y)-\log\pi_\phi^t(y),\\
A_t&=-\sg[\ell_t(y_t)],
\end{aligned}
\label{eq:adv}
\end{equation}
where $\sg$ stops the gradient~\cite{tm2025opd,ma2026mopd}. We substitute $A_t$ for the group-normalized reward in GRPO~\cite{shao2024deepseekmath}, with clipping and no reference-model KL term. We denote this loss by $\mathcal{L}_{\mathrm{OPD}}$. The mean penalty at a fixed prefix is
\begin{equation}
D_t:=\mathbb{E}_{y\sim\pi_\theta^t}[\ell_t(y)]=\mathrm{KL}(\pi_\theta^t\,\|\,\pi_\phi^t).
\label{eq:rkl}
\end{equation}
Our update analysis holds at the rollout parameters, with $\mathbf{c}_t$ fixed and before response averaging. Each token receives only its own $A_t$, with no return from later positions. Under these conditions the expected OPD descent direction is $-\nabla_\theta D_t$ (\cref{app:theory}).

\subsection{Language-style gap and visual evidence}
\label{sec:gap}
The penalty $\ell_t(y)$ compares the student with a teacher that conditions on both $\mathbf{v}$ and $\mathbf{c}_t$. To isolate the teacher's direct image contribution, we rescore the same candidate at fixed $\mathbf{c}_t$ with $\mathbf{v}$ removed.

\begin{definition}[Language-style gap and visual evidence]
\label{def:gap-evidence}
At fixed $(\mathbf{v},\mathbf{c}_t)$, define
\begin{equation}
\begin{aligned}
g_t(y)&:=\log\frac{\pi_\theta^t(y)}{\pi_\phi(y\mid\mathbf{c}_t)},\\
e_t(y)&:=\log\frac{\pi_\phi^t(y)}{\pi_\phi(y\mid\mathbf{c}_t)}.
\end{aligned}
\label{eq:split}
\end{equation}
Their student-weighted means are $G_t:=\mathbb{E}_{y\sim\pi_\theta^t}[g_t(y)]$ and $E_t:=\mathbb{E}_{y\sim\pi_\theta^t}[e_t(y)]$.
\end{definition}

\Needspace{20\baselineskip}
\begin{wrapfigure}{r}{0.48\textwidth}
\centering
\includegraphics[width=\linewidth]{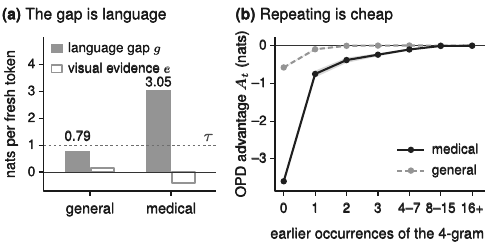}
\caption{\textbf{Language gap and repetition on MIMIC-CXR.} (a) On fresh tokens from the 2B student, the language gap $g$ is larger for UniRG-CXR (medical) than for its general-purpose base Qwen3-VL-8B (general); hollow bars show visual evidence $e$. (b) OPD's advantage of a token against the number of earlier occurrences of the 4-gram it completes, on the student's greedy reports. Shading shows 95\% confidence intervals.}
\label{fig:gap-probe}
\end{wrapfigure}

The visual evidence $e_t(y)$ is the change in the teacher's log-probability when $\mathbf{v}$ is supplied. The language-style gap $g_t(y)$ is the remaining log-ratio between $\pi_\theta^t(y)$ and $\pi_\phi(y\mid\mathbf{c}_t)$. We use this as an operational measure of residual discrepancy under image-free teacher scoring. Differences in terminology and report format can contribute to it, along with content differences and the student's dependence on $\mathbf{v}$.

Adding and subtracting $\log\pi_\phi(y\mid\mathbf{c}_t)$ in \cref{eq:adv} gives $\ell_t(y)=g_t(y)-e_t(y)$. Taking expectations under $\pi_\theta^t$ yields
\begin{equation}
\begin{aligned}
D_t&=G_t-E_t,\\
G_t&=\mathrm{KL}\big(\pi_\theta^t\,\|\,\pi_\phi(\cdot\mid\mathbf{c}_t)\big)\ge0.
\end{aligned}
\label{eq:klsplit}
\end{equation}
Thus $G_t=0$ exactly when $\pi_\theta^t=\pi_\phi(\cdot\mid\mathbf{c}_t)$, and $E_t$ can take either sign. \cref{fig:gap-probe}(a) compares the measured terms for a general-purpose teacher and a specialist trained from it.

A decrease in $D_t$ can arise from reducing $G_t$, increasing $E_t$, or both. The decomposition alone does not determine whether an update favors specialist wording or a predictable continuation. This depends on how the training signal weights candidate tokens, which we examine next.

\subsection{OPD and SFT updates}
\label{sec:updates}
OPD obtains feedback on tokens sampled by $\pi_\theta$. SFT on teacher outputs directly supervises tokens selected by $\pi_\phi$. We compare their updates to determine how each supervises tokens the student rarely samples, motivating their combination in \cref{sec:mmedopd}.

Let $\mathcal{R}$ contain the teacher's greedy responses, generated once before training. SFT on $\mathcal{R}$ implements sequence-level knowledge distillation~\cite{kim2016seqkd} and minimizes
\begin{equation}
\begin{aligned}
&\mathcal{L}_{\mathrm{SFT}}(\theta,\mathcal{R})\\
&\quad=-\mathbb{E}_{(\mathbf{x},\mathbf{y})\sim\mathcal{R}}\Big[\frac{1}{|\mathbf{y}|}\sum_{t=1}^{|\mathbf{y}|}\log\pi_\theta(y_t\mid\mathbf{v},\mathbf{c}_t)\Big].
\end{aligned}
\label{eq:sft_loss}
\end{equation}
For comparison, we also state the expected SFT direction for targets sampled from $\pi_\phi^t$. The greedy case is the one used in $\mathcal{R}$.

\begin{proposition}[Local OPD and SFT directions]
\label{prop:token-updates}
At fixed $(\mathbf{v},\mathbf{c}_t)$, under the update conditions of \cref{sec:opd}, the expected OPD descent direction is
\begin{equation}
\begin{aligned}
-\nabla_\theta D_t&=\sum_y\pi_\theta^t(y)\big(D_t-\ell_t(y)\big)\nabla_\theta\log\pi_\theta^t(y),\\
D_t-\ell_t(y)&=\big(e_t(y)-E_t\big)-\big(g_t(y)-G_t\big).
\end{aligned}
\label{eq:dopd}
\end{equation}
For a target sampled from $\pi_\phi^t$, the expected SFT descent direction is
\begin{equation}
\nabla_\theta\mathbb{E}_{y\sim\pi_\phi^t}\big[\log\pi_\theta^t(y)\big]=\sum_y\pi_\phi^t(y)\nabla_\theta\log\pi_\theta^t(y).
\label{eq:dsft}
\end{equation}
For a greedy target $y_t$, the direction is $\nabla_\theta\log\pi_\theta^t(y_t)$.
\end{proposition}

Both updates are sums of $\nabla_\theta\log\pi_\theta^t(y)$. OPD assigns each candidate the coefficient $\pi_\theta^t(y)(D_t-\ell_t(y))$, whose sign follows its penalty relative to $D_t$. SFT assigns the teacher weight $\pi_\phi^t(y)$, independently of student sampling. \cref{fig:teaser}(a) illustrates OPD's penalties on the student's own report. Two consequences follow.

\begin{corollary}[Rare tokens and predictable repetitions]
\label{cor:sampling-feedback}
Under \cref{prop:token-updates}, with the teacher fixed:
\begin{enumerate}
\item As $\pi_\theta^t(y)\to0$, its OPD coefficient in \cref{eq:dopd} tends to zero, including when $\ell_t(y)<D_t$. The SFT target weight remains $\pi_\phi^t(y)$, or one for the selected greedy target.
\item If $y$ continues a repetition and $D_t>-\log\pi_\phi^t(y)$, its OPD coefficient is positive. If also $\pi_\phi^t(y)=\pi_\phi(y\mid\mathbf{c}_t)$, then $e_t(y)=0$ and this positive coefficient occurs without a direct image contribution for $y$.
\end{enumerate}
\end{corollary}

The repetition condition requires sufficient teacher probability for the continuation. The proofs of \cref{prop:token-updates,cor:sampling-feedback} are given in \cref{app:theory}.

\noindent\textbf{Complementary supervision.} SFT supplies specialist wording and image-dependent content through fixed targets in $\mathcal{R}$. OPD supplies teacher feedback at student-generated $\mathbf{c}_t$, including those outside $\mathcal{R}$. Its visual contribution $e_t(y)-E_t$ can be weak when $\pi_\theta^t(y)$ is small or opposed by $g_t(y)-G_t$. This motivates combining SFT with OPD and reducing the SFT contribution as the residual mismatch decreases (\cref{fig:teaser}(b--d)). Transfer from SFT prefixes to student prefixes depends on the shared parameters' generalization.

\subsection{AdaOPD: adaptive weighting}
\label{sec:mmedopd}
\label{sec:framework}
At step $s$, AdaOPD balances SFT on $\mathcal{R}$ and OPD on student rollouts using a trade-off weight $\mu_s\in[0,1]$ (\cref{fig:method}(b)):
\begin{equation}
\mathcal{L}(\theta)=(1-\mu_s)\,\mathcal{L}_{\mathrm{OPD}}(\theta)+\mu_s\,\mathcal{L}_{\mathrm{SFT}}(\theta,\mathcal{R}).
\label{eq:mu}
\end{equation}
The residual gap motivates setting this trade-off adaptively.

\noindent\textbf{Theoretical formulation.} At the teacher target $\pi_\theta^t=\pi_\phi^t$, $g_t(y)=e_t(y)$, giving
\begin{equation}
G_t=E_t=\mathrm{KL}\big(\pi_\phi^t\,\|\,\pi_\phi(\cdot\mid\mathbf{c}_t)\big).
\label{eq:target}
\end{equation}
This gap can be positive, motivating tolerance of a nonzero residual. Guided by \cref{sec:updates}, we choose
\begin{equation}
\mu_s=f\!\left(\mathbb{E}_s[G_t]\right),\qquad f:\mathbb{R}\to[0,1],
\label{eq:mu_theory}
\end{equation}
Here $\mathbb{E}_s$ averages over student rollout prefixes at step $s$, and $f$ is nondecreasing. The analysis motivates this dependence but does not prescribe $f$.

\noindent\textbf{Practical implementation.} Since $\mathbb{E}_{y\sim\pi_\theta^t}[g_t(y)]=G_t$, we measure $g_t(y_t)$ on student rollouts. We compute the pooled mean $\hat g_s$ over \emph{fresh} tokens, which do not complete a 4-gram occurring earlier in the same response, to limit dilution by repeated copies predictable to the student and image-free teacher. We smooth it as $\bar g_s=0.9\bar g_{s-1}+0.1\hat g_s$, initialized at $\bar g_0=\hat g_0$. Filtering changes the sampling distribution, so $\bar g_s$ is a proxy for the rollout-averaged gap. We implement \cref{eq:mu_theory} as
\begin{equation}
\mu_s=\operatorname{clip}\!\Big(\frac{\bar g_s-\tau}{\max(\bar g_0-\tau,\,1)},\,0,\,1\Big).
\label{eq:musched}
\end{equation}
Here $\tau$ is a residual tolerance: $\mu_s=0$ when $\bar g_s\le\tau$. The denominator scales the excess by its initial value, with a minimum scale of one nat. The filtering, tolerance, and clipped linear mapping are design choices. We use $\tau=1$ nat by default and select it per setting on a validation split (\cref{app:tau}).

Measuring $g_t(y_t)$ adds one image-free teacher pass per rollout and reuses the student's samples and log-probabilities. The complete procedure appears in \cref{alg:adaopd}, with implementation details in \cref{app:details} and weighting-rule comparisons in \cref{tab:framework}.

\section{Experimental Setup}
\label{sec:setup}

\noindent\textbf{Settings.} The student is Qwen3-VL-2B-Instruct~\cite{qwen3vl}; the teachers are 8B medical VLMs of the same family and share its tokenizer. Three settings distill the chest X-ray report model UniRG-CXR~\cite{unirgcxr}, whose language-style gap to the student is large ($\hat g=\nGapRRG$ nats, \cref{sec:mmedopd}). With \emph{one teacher}, the student learns reports from UniRG-CXR on 20{,}000 MIMIC-CXR~\cite{johnson2019mimiccxr} studies. With \emph{two teachers}, it learns reports from UniRG-CXR and VQA from MediX-R1~\cite{mullappilly2026medixr1}, on 10{,}000 prompts each. With a \emph{new teacher for a trained student}, the same two teachers train a student already distilled for VQA (\cref{app:s9}). A fourth setting, \emph{reasoning VQA}, is a control: MediX-R1 alone, on PMC-VQA~\cite{zhang2023pmcvqa} questions, has a small gap ($\hat g=\nGapVQA$), so AdaOPD should reduce to OPD. Reports are tested on ReXrank's MIMIC-CXR test set~\cite{rexrank} and on the external IU X-ray set~\cite{demner2016iuxray}, VQA on PMC-VQA, MedXpertQA~\cite{zuo2025medxpertqa} and the health-and-medicine subjects of MMMU~\cite{yue2024mmmu} (MMMU-H\&M; \cref{app:data}).

\noindent\textbf{Baselines.} All methods use the same prompts and teacher outputs $\mathcal{R}$ (\cref{tab:framework}). \emph{Label SFT} fine-tunes on the reference reports and \emph{offline KD}~\cite{kim2016seqkd} on $\mathcal{R}$. \emph{OPD} (\cref{sec:opd}) and \emph{GKD}~\cite{agarwal2024gkd} train only on the student's own samples: in OPD the teacher scores each sampled token, while GKD matches the teacher's distribution over tokens at every position. The remaining baselines mix imitation of $\mathcal{R}$ with OPD as in \cref{eq:mu}, with a preset weight $\mu_s$: \emph{CHORD}~\cite{zhang2025chord} decays it from 1 to 0 over training (its authors' own schedule is ablated in \cref{sec:analysis}), \emph{CHORD-$\varphi$} keeps it at 0.1 and reweights the SFT target tokens, and \emph{two-stage} training switches from offline KD to OPD halfway.

\noindent\textbf{Training and evaluation.} All methods of a setting train with the same budget: 300 steps on 64 prompts each, about one pass over its 20{,}000 training prompts, with one learning rate and responses of at most 512 tokens (2{,}048 with the VQA teacher; \cref{app:details}). The mixtures also use 64 teacher outputs for SFT per step. Test responses are decoded greedily. The main report metric is 1/RadCliQ-v1~\cite{yu2023radcliq}, ReXrank's headline metric: RadCliQ predicts how many errors a radiologist would find in a report, so a higher reciprocal is better. We also report RadGraph-F1~\cite{jain2021radgraph} and RaTEScore~\cite{zhao2024ratescore} (clinical entities shared with the reference report), CheXbert F1~\cite{smit2020chexbert} (five common findings) and GREEN~\cite{ostmeier2024green} (a language-model judge of clinically significant errors). \emph{Trunc.}\ is the share of test reports that reach the length limit, a sign of repetition loops. VQA is scored by accuracy.

\noindent\textbf{Seeds and significance.} A single run is noisy, so we train every method with three seeds on one GPU type and report mean $\pm$ standard deviation. We also compare methods seed by seed: a difference is \emph{significant} when the 95\% interval of a paired bootstrap over test cases excludes zero (\cref{app:noise,fig:forest}).

\section{Results}
\label{sec:results}

\begin{table*}[!htbp]
\centering
\small
\resizebox{\textwidth}{!}{\begin{tabular}{l ccccc ccc c}\toprule
& \multicolumn{5}{c}{MIMIC-CXR (ReXrank test)} & \multicolumn{3}{c}{IU X-ray (external)} & \\\cmidrule(lr){2-6}\cmidrule(lr){7-9}
Method & 1/RadCliQ & RadGraph & RaTE & CheXbert-5 & GREEN & 1/RadCliQ & RadGraph & RaTE & Trunc.\ (\%)\\
\midrule
\rowcolor{gray!12}General student (Qwen3-VL-2B) & 0.548 & 11.1 & 50.8 & 27.8 & 21.2 & 0.678 & 15.0 & 55.5 & 48.9 \\
\rowcolor{gray!12}Specialized teacher (UniRG-CXR-8B) & 1.278 & 29.7 & 63.9 & 65.6 & 40.4 & 3.228 & 37.6 & 70.9 & 0.0 \\
\midrule
Label SFT & 0.818{\scriptsize$\pm$0.015} & 18.3{\scriptsize$\pm$0.4} & 56.4{\scriptsize$\pm$0.2} & 41.5{\scriptsize$\pm$3.5} & 29.3{\scriptsize$\pm$0.8} & 1.551{\scriptsize$\pm$0.234} & 24.1{\scriptsize$\pm$3.7} & 62.2{\scriptsize$\pm$3.7} & 4.1{\scriptsize$\pm$2.7} \\
Offline KD~\cite{kim2016seqkd} & 0.841{\scriptsize$\pm$0.019} & 20.0{\scriptsize$\pm$0.2} & 56.9{\scriptsize$\pm$0.4} & 43.4{\scriptsize$\pm$5.0} & 30.3{\scriptsize$\pm$0.1} & 1.441{\scriptsize$\pm$0.068} & 24.8{\scriptsize$\pm$0.4} & 66.0{\scriptsize$\pm$1.1} & 6.9{\scriptsize$\pm$2.7} \\
OPD~\cite{tm2025opd,ma2026mopd} & 0.726{\scriptsize$\pm$0.074} & 17.4{\scriptsize$\pm$0.9} & 56.5{\scriptsize$\pm$2.2} & 39.1{\scriptsize$\pm$10.3} & 24.8{\scriptsize$\pm$1.9} & 1.749{\scriptsize$\pm$0.094} & 26.9{\scriptsize$\pm$0.2} & 67.7{\scriptsize$\pm$0.8} & 22.4{\scriptsize$\pm$18.3} \\
GKD~\cite{agarwal2024gkd} & 0.919{\scriptsize$\pm$0.013} & 21.6{\scriptsize$\pm$0.2} & 59.0{\scriptsize$\pm$0.3} & 42.7{\scriptsize$\pm$5.7} & 31.0{\scriptsize$\pm$0.4} & 1.892{\scriptsize$\pm$0.109} & \textbf{28.9}{\scriptsize$\pm$0.2} & \textbf{68.1}{\scriptsize$\pm$0.5} & \textbf{0.0}{\scriptsize$\pm$0.0} \\
CHORD~\cite{zhang2025chord} & 0.913{\scriptsize$\pm$0.015} & 21.5{\scriptsize$\pm$0.3} & 59.1{\scriptsize$\pm$0.6} & 51.5{\scriptsize$\pm$3.4} & 30.1{\scriptsize$\pm$1.4} & 1.702{\scriptsize$\pm$0.227} & 27.4{\scriptsize$\pm$1.2} & 67.1{\scriptsize$\pm$1.0} & 1.2{\scriptsize$\pm$0.3} \\
CHORD-$\varphi$~\cite{zhang2025chord} & 0.742{\scriptsize$\pm$0.129} & 18.5{\scriptsize$\pm$1.4} & 57.6{\scriptsize$\pm$0.9} & 42.1{\scriptsize$\pm$6.6} & 26.2{\scriptsize$\pm$2.0} & 1.746{\scriptsize$\pm$0.157} & 26.9{\scriptsize$\pm$1.1} & 68.1{\scriptsize$\pm$1.3} & 27.5{\scriptsize$\pm$37.6} \\
Two-stage & 0.892{\scriptsize$\pm$0.034} & 21.4{\scriptsize$\pm$1.0} & 58.9{\scriptsize$\pm$1.2} & \textbf{52.1}{\scriptsize$\pm$0.7} & 30.4{\scriptsize$\pm$3.1} & 1.563{\scriptsize$\pm$0.176} & 27.0{\scriptsize$\pm$0.9} & 67.0{\scriptsize$\pm$0.3} & 3.4{\scriptsize$\pm$5.5} \\
AdaOPD (ours) & \textbf{0.931}{\scriptsize$\pm$0.005} & \textbf{22.0}{\scriptsize$\pm$0.3} & \textbf{59.7}{\scriptsize$\pm$0.6} & 50.3{\scriptsize$\pm$4.7} & \textbf{31.2}{\scriptsize$\pm$1.0} & \textbf{1.950}{\scriptsize$\pm$0.030} & 28.7{\scriptsize$\pm$0.0} & 68.0{\scriptsize$\pm$0.1} & 0.8{\scriptsize$\pm$0.9} \\
\bottomrule
\end{tabular}
}
\caption{\textbf{Report generation} (teacher UniRG-CXR-8B, student Qwen3-VL-2B-Instruct). AdaOPD has the best 1/RadCliQ on both test sets. Mean $\pm$ s.d.\ across three seeds at the final checkpoint, greedy decoding, findings and impression; best trained method in bold. Shaded rows are references and are not ranked. Trunc.: MIMIC-CXR reports that reach the length limit. RadGraph, RaTE, CheXbert-5, and GREEN are shown on a 0--100 scale.}
\label{tab:s5}
\end{table*}

With one threshold, $\tau=1$, AdaOPD is the best method on MIMIC-CXR in all three settings with the report teacher: its 1/RadCliQ is \nSfiveMmed{} with one teacher, \nSsixMmed{} with two and \nSnineMmed{} for the trained student (\cref{tab:s5,tab:s6,tab:s9}). OPD and offline KD are significantly worse on every MIMIC-CXR seed of every setting, and no baseline is consistent across settings: GKD is second with one teacher (\nSfiveGkd) but ends at \nSsixGkd{} and \nSnineGkd{} in the other two, and CHORD is second for the trained student (\nSnineChord) but far lower on IU X-ray there and with one teacher (\nSnineIuChord{} and \nIuChord, against \nSnineIuMmed{} and \nIuMmed). Over all seeds, both test sets and both choices of SFT data in \cref{tab:s6}, AdaOPD is significantly better than GKD, CHORD or two-stage training in 42 of 66 paired comparisons and significantly worse in two (\cref{fig:forest}). On the external IU X-ray set it is the best method with one teacher and on par with the best in the other two.

\subsection{Report generation with one teacher}
\label{sec:res_rrg}

AdaOPD has the best 1/RadCliQ on MIMIC-CXR and on the external IU X-ray set, and the best RadGraph-F1, RaTEScore and GREEN on MIMIC-CXR (\cref{tab:s5}). It is also the most stable: on both test sets its lowest seed is above the mean of every baseline. No baseline is significantly better than AdaOPD on any seed of either test set.

\begin{figure*}[!htbp]
\begin{minipage}[c]{0.54\linewidth}
\includegraphics[width=\linewidth]{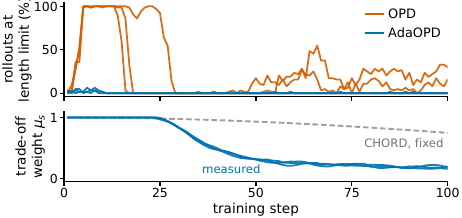}
\end{minipage}\hfill
\begin{minipage}[c]{0.44\linewidth}
\caption{\textbf{AdaOPD reduces repetition loops during training.} We distill a chest X-ray report teacher into a 2B student on MIMIC-CXR. Each solid curve represents one of the three random repeated runs per method. Top: The fraction of training rollouts that hit the generation length limit. This fraction rises to nearly 100\% early in all three OPD runs, mostly due to repeated text, and stays near zero for AdaOPD. Bottom: AdaOPD's trade-off weight $\mu_s$ starts at 1 and decreases as the gap closes. The dashed line shows CHORD's preset fixed schedule.}
\label{fig:obs}
\end{minipage}
\end{figure*}
OPD is the weakest trained student on MIMIC-CXR: its rollouts collapse into repetition loops within the first training steps (\cref{fig:obs}), and its test reports do not recover. Imitation alone avoids the collapse but learns slowly: offline KD ends at \nSfiveOffkd{} (label SFT: \nSfiveSft), a score that AdaOPD passes within its first 100 steps on every seed (\cref{fig:dyn}), and has the lowest IU X-ray score of all trained students. At this budget further imitation is worth less than on-policy steps: two-stage training, which swaps the second half of offline KD for OPD, ends higher on both test sets. Against the two mixtures with a preset schedule, two-stage training and CHORD, AdaOPD is significantly better on two of three seeds on MIMIC-CXR and on all three on IU X-ray. CHORD-$\varphi$'s constant weight of 0.1 does not prevent the collapse (Trunc.\ in \cref{tab:s5}). GKD, whose dense loss also avoids the collapse, is second on both test sets; AdaOPD is significantly better on two of three MIMIC-CXR seeds and on one IU X-ray seed.

\noindent\textbf{Convergence and cost.} AdaOPD is within \nSpeedMmedMax{} of its final 1/RadCliQ after 100 of the 300 steps on every seed, while CHORD is still \nSpeedChordLo--\nSpeedChordHi{} below its own (\cref{fig:dyn}). A run takes \nWallMmed{} hours on four A40 GPUs, against \nWallOpd{} for OPD and \nWallGkd{} for GKD.

\noindent\textbf{A larger student.} The collapse is not specific to the 2B student. With Qwen3-VL-4B as the student, the language gap is larger (\cref{tab:atlas}) and OPD loops on every seed. AdaOPD, with $\tau=0$ selected on validation, never loops and has the best MIMIC-CXR mean (\nBFourMmed{} against \nBFourGkd{} for GKD, the best baseline) and the fewest truncated reports (\cref{app:s5_4b}).

\subsection{Two teachers}
\label{sec:res_mt}

\begin{table*}[!htbp]
\centering
\small
\resizebox{\textwidth}{!}{\begin{tabular}{l cccc ccc}\toprule
& \multicolumn{4}{c}{Reports (UniRG-CXR)} & \multicolumn{3}{c}{VQA (MediX-R1)} \\\cmidrule(lr){2-5}\cmidrule(lr){6-8}
Method & 1/RadCliQ & RaTE & GREEN & IU 1/RadCliQ & PMC-VQA & MedXpertQA & MMMU-H\&M \\
\midrule
\rowcolor{gray!12}General student (Qwen3-VL-2B) & 0.548 & 50.8 & 21.2 & 0.678 & 46.3 & 16.3 & 41.9 \\
\rowcolor{gray!12}Specialized teachers (UniRG-CXR-8B / MediX-R1-8B) & 1.278 & 63.9 & 40.4 & 3.228 & 53.0 & 30.2 & 68.4 \\
\midrule
Offline KD~\cite{kim2016seqkd} & 0.788{\scriptsize$\pm$0.013} & 56.6{\scriptsize$\pm$0.3} & 28.7{\scriptsize$\pm$0.4} & 1.715{\scriptsize$\pm$0.166} & 46.0{\scriptsize$\pm$2.7} & 17.6{\scriptsize$\pm$0.9} & 43.6{\scriptsize$\pm$3.0} \\
OPD~\cite{tm2025opd,ma2026mopd} & 0.619{\scriptsize$\pm$0.143} & 53.9{\scriptsize$\pm$3.7} & 22.0{\scriptsize$\pm$5.9} & 1.478{\scriptsize$\pm$0.604} & 46.6{\scriptsize$\pm$2.7} & 17.1{\scriptsize$\pm$2.1} & 46.1{\scriptsize$\pm$1.1} \\
GKD~\cite{agarwal2024gkd} & 0.847{\scriptsize$\pm$0.008} & 57.8{\scriptsize$\pm$0.6} & 28.4{\scriptsize$\pm$0.9} & 1.902{\scriptsize$\pm$0.082} & 47.9{\scriptsize$\pm$0.3} & 19.9{\scriptsize$\pm$0.4} & 46.4{\scriptsize$\pm$1.3} \\
CHORD~\cite{zhang2025chord} (both) & 0.874{\scriptsize$\pm$0.027} & 58.9{\scriptsize$\pm$0.2} & 29.6{\scriptsize$\pm$0.8} & \textbf{1.933}{\scriptsize$\pm$0.015} & 47.0{\scriptsize$\pm$1.6} & 19.8{\scriptsize$\pm$0.4} & 46.6{\scriptsize$\pm$2.8} \\
CHORD~\cite{zhang2025chord} (report) & 0.892{\scriptsize$\pm$0.036} & 58.1{\scriptsize$\pm$1.1} & 28.9{\scriptsize$\pm$1.7} & 1.589{\scriptsize$\pm$0.243} & 49.1{\scriptsize$\pm$1.0} & 20.9{\scriptsize$\pm$0.6} & 47.5{\scriptsize$\pm$4.3} \\
Two-stage (both) & 0.888{\scriptsize$\pm$0.033} & 58.3{\scriptsize$\pm$1.1} & 29.7{\scriptsize$\pm$0.8} & 1.785{\scriptsize$\pm$0.205} & 48.7{\scriptsize$\pm$0.4} & 19.1{\scriptsize$\pm$0.5} & 46.8{\scriptsize$\pm$1.1} \\
Two-stage (report) & 0.888{\scriptsize$\pm$0.041} & 58.6{\scriptsize$\pm$0.5} & 29.4{\scriptsize$\pm$0.3} & 1.840{\scriptsize$\pm$0.069} & 48.1{\scriptsize$\pm$1.0} & \textbf{21.2}{\scriptsize$\pm$1.0} & 47.3{\scriptsize$\pm$2.9} \\
AdaOPD (ours) & \textbf{0.920}{\scriptsize$\pm$0.008} & \textbf{59.3}{\scriptsize$\pm$0.6} & \textbf{30.7}{\scriptsize$\pm$0.6} & 1.915{\scriptsize$\pm$0.018} & \textbf{49.5}{\scriptsize$\pm$1.0} & 20.8{\scriptsize$\pm$0.7} & \textbf{49.5}{\scriptsize$\pm$3.8} \\
\bottomrule
\end{tabular}
}
\caption{\textbf{Two teachers, one student.} AdaOPD uses only the report teacher's outputs for SFT. The report teacher is far from the student in language, while the VQA teacher is close ($\hat g=\nGapVQA$ against $\nGapRRG$). Report metrics are as in \cref{tab:s5}; VQA accuracy is reported in \%. Trained rows show mean $\pm$ s.d.\ over three seeds. Both/report denotes SFT on outputs from both teachers/the report teacher only. The response limit is 2,048 tokens (\cref{sec:setup}).}
\label{tab:s6}
\end{table*}

One student now learns from both teachers (\cref{tab:s6}). AdaOPD uses only the report teacher's outputs for SFT, because the VQA teacher's gap starts below $\tau$ and stays at most \nGapSsixVqaHi{} during training. It has the best MIMIC-CXR 1/RadCliQ, RaTEScore and GREEN, and the best PMC-VQA and MMMU-H\&M accuracy. OPD collapses on the report task as it does with one teacher.

On MIMIC-CXR, AdaOPD is significantly better on all three seeds than GKD and than CHORD, which uses both teachers' outputs for SFT; on IU X-ray the three are close and none is consistently ahead. To separate the schedule from the choice of teacher, we also restrict CHORD and two-stage training to the report teacher. AdaOPD remains significantly better than either variant on two of three seeds on both test sets (the two-stage variant is significantly better on one MIMIC-CXR seed), so the measured schedule adds to the choice of teacher. These report-only runs, AdaOPD's included, take the teacher's outputs from the 20{,}000 studies of the one-teacher setting (\cref{app:data}).

\subsection{A new teacher for a trained student}
\label{sec:res_new}
A student already in use may later need a teacher for a new task. We add the report teacher to a student that was trained for VQA, the OPD student of \cref{tab:s2}, with the data and protocol of the two-teacher setting (\cref{tab:s9}). OPD collapses again: \nSnineTruncOpd\% of its test reports reach the length limit. AdaOPD has the best MIMIC-CXR mean, \nSnineMmed{} against \nSnineChord{} for the runner-up CHORD: it is significantly better than CHORD on one MIMIC-CXR seed and on all three IU X-ray seeds, and than every other baseline on all three MIMIC-CXR seeds. It is also the only method whose mean accuracy stays above the starting student's on all three VQA benchmarks.

\Needspace{15\baselineskip}
\subsection{A teacher close in language}
\label{sec:res_vqa}
\begin{wraptable}{r}{0.54\textwidth}
\centering
\small
\resizebox{\linewidth}{!}{\begin{tabular}{l ccc}\toprule
Method & PMC-VQA & MedXpertQA & MMMU-H\&M \\
\midrule
\rowcolor{gray!12}General student (Qwen3-VL-2B) & 46.3 & 16.3 & 41.9 \\
\rowcolor{gray!12}Specialized teacher (MediX-R1-8B) & 53.0 & 30.2 & 68.4 \\
\midrule
Offline KD~\cite{kim2016seqkd} & 46.1{\scriptsize$\pm$0.3} & 17.3{\scriptsize$\pm$1.4} & 44.8{\scriptsize$\pm$2.0} \\
GKD~\cite{agarwal2024gkd} & 46.7{\scriptsize$\pm$1.0} & 17.8{\scriptsize$\pm$0.7} & 42.6{\scriptsize$\pm$0.8} \\
CHORD~\cite{zhang2025chord} & 47.3{\scriptsize$\pm$0.8} & \textbf{19.3}{\scriptsize$\pm$0.6} & 46.3{\scriptsize$\pm$3.4} \\
Two-stage & 47.9{\scriptsize$\pm$0.7} & 19.0{\scriptsize$\pm$1.1} & \textbf{48.5}{\scriptsize$\pm$0.8} \\
OPD~\cite{tm2025opd,ma2026mopd} $=$ AdaOPD (ours) & \textbf{48.3}{\scriptsize$\pm$1.0} & \textbf{19.3}{\scriptsize$\pm$1.3} & 44.9{\scriptsize$\pm$3.0} \\
\bottomrule
\end{tabular}
}
\caption{\textbf{A teacher close in language} (MediX-R1-8B, reasoning VQA, accuracy in \%). The teacher's gap is below $\tau$, so AdaOPD uses no SFT and its training is OPD's (one row). Trained rows show mean $\pm$ s.d.\ over three seeds.}
\label{tab:s2}
\end{wraptable}
This control tests whether AdaOPD interferes when no SFT is needed. The VQA teacher alone has a gap of \nGapVQA{} nats, below $\tau$, so $\mu_s=0$ at every step and AdaOPD trains exactly as OPD (\cref{tab:s2}). SFT is not needed here: OPD does not loop with this teacher (at most \nSTwoOpdMaxClip{} of a step's rollouts reach the length limit), and offline KD leaves PMC-VQA accuracy where it started (\nSTwoOffkdPmc{} against \nSTwoBasePmc). OPD has the best PMC-VQA accuracy, ties the best on MedXpertQA and is above GKD on all three benchmarks; the fixed mixtures are ahead only on MMMU-H\&M (136 questions). AdaOPD thus leaves training with a close teacher unchanged, without being told that the teacher is close.

\wrapclear
\subsection{Analysis}
\label{sec:analysis}
\noindent\textbf{When does OPD loop?} OPD loops when the language-style gap is large and stays large; a large gap at the start is not enough. Three controls show this (details in \cref{app:analysis}). \emph{(a) A closer teacher.} With QoQ-Med~\cite{dai2025qoq} at $\hat g=\nGapQoq$ in place of UniRG-CXR, OPD does not loop, but there is little to learn: the student ends level with this teacher, which is far below UniRG-CXR (1/RadCliQ \nQoqTeacher{} against \nUnirgTeacher). \emph{(b) A large gap that closes.} Three of Med-R1's modality experts~\cite{lai2025medr1} are as far from their base model, the student in this control, as UniRG-CXR is from ours ($\hat g$ from \nGapSoneFarLo{} to \nGapSoneFarHi), yet OPD closes these gaps to at most \nGapSoneOpdHi{} within 100 steps and never loops; with UniRG-CXR the gap is still \nGapOpdHundred{} after 100 steps. AdaOPD follows the gap here as well: its trade-off weight falls below 0.1 by step \nSoneMuLowLo--\nSoneMuLowHi, after which it trains as OPD (\cref{app:s1}). \emph{(c) A smaller gap.} Started from a student that offline KD has moved toward UniRG-CXR, OPD loops for fewer steps, and from $\hat g=\nDoseGapHundred$ not at all (\cref{app:sched}). Simple fixes of OPD do not remove the loop: a repetition penalty, a lower learning rate and a KL penalty to the initial student all still loop (\cref{app:opdfix}).

\noindent\textbf{The gap as a diagnostic.} The gap can be measured before training: scoring 128 samples of the student with a teacher takes about a quarter of an hour on one GPU and indicates whether OPD from this teacher will need imitation. Across \nAtlasN{} teacher--student pairs, only narrow specialists have gaps above 2 nats (\cref{app:atlas}).

\Needspace{24\baselineskip}
\begin{wraptable}{r}{0.54\textwidth}
\centering
\small
\resizebox{\linewidth}{!}{\begin{tabular}{l c c c c}\toprule
 & & \multicolumn{2}{c}{MIMIC-CXR} & IU X-ray \\\cmidrule(lr){3-4}\cmidrule(lr){5-5}
Variant & Loop & 1/RadCliQ & $\Delta$ & 1/RadCliQ \\
\midrule
\rowcolor{gray!12}AdaOPD & 0 & 0.931{\scriptsize$\pm$0.005} & -- & 1.950{\scriptsize$\pm$0.030} \\
\midrule
\multicolumn{5}{l}{\emph{Schedule of $\mu_s$} (ours: from the measured gap)} \\
\quad None, $\mu_s=0$ (OPD~\cite{tm2025opd,ma2026mopd}) & 12--24 & 0.726{\scriptsize$\pm$0.074} & $-0.205$ & 1.749{\scriptsize$\pm$0.094} \\
\quad Constant, $\mu_s=\nMuMeanSfive$ & 10--12 & 0.926{\scriptsize$\pm$0.007} & $-0.005$ & 1.937{\scriptsize$\pm$0.021} \\
\quad Cosine over 300 steps (CHORD~\cite{zhang2025chord}) & 0 & 0.913{\scriptsize$\pm$0.015} & $-0.018$ & 1.702{\scriptsize$\pm$0.227} \\
\quad Cosine over 100 steps & 0 & 0.924{\scriptsize$\pm$0.010} & $-0.007$ & 1.893{\scriptsize$\pm$0.050} \\
\quad Cosine over 50 steps & 0 & 0.860{\scriptsize$\pm$0.123} & $-0.071$ & 1.841{\scriptsize$\pm$0.153} \\
\quad CHORD authors' schedule & 0 & 0.897{\scriptsize$\pm$0.099} & $-0.034$ & 1.710{\scriptsize$\pm$0.414} \\
\midrule
\multicolumn{5}{l}{\emph{Signal behind $\mu_s$} (ours: language gap on fresh tokens)} \\
\quad Language gap on all tokens & 0 & 0.931{\scriptsize$\pm$0.030} & $+0.000$ & 1.941{\scriptsize$\pm$0.012} \\
\quad Reverse KL & 0 & 0.924{\scriptsize$\pm$0.020} & $-0.007$ & 1.895{\scriptsize$\pm$0.028} \\
\quad Reverse KL, $\tau=\nKlmTau$ & 0 & 0.920{\scriptsize$\pm$0.048} & $-0.011$ & 1.927{\scriptsize$\pm$0.010} \\
\midrule
\multicolumn{5}{l}{\emph{Smoothing and threshold} (ours: moving average, $\tau=1$)} \\
\quad No moving average & 0 & 0.940{\scriptsize$\pm$0.025} & $+0.010$ & 1.926{\scriptsize$\pm$0.014} \\
\quad $\tau=0.5$ & 0 & 0.929{\scriptsize$\pm$0.015} & $-0.002$ & 1.936{\scriptsize$\pm$0.017} \\
\quad $\tau=1.5$ & 0 & 0.914{\scriptsize$\pm$0.016} & $-0.017$ & 1.959{\scriptsize$\pm$0.048} \\
\bottomrule
\end{tabular}
}
\caption{\textbf{How $\mu_s$ is set} (report generation, 2B student, three seeds per row). Each row changes one component of AdaOPD and keeps the others; every row is \cref{eq:mu} with OPD's loss and the same teacher outputs. Constant: AdaOPD's mean $\mu_s$. Cosine: from 1 to 0 over the given steps, then OPD; CHORD authors': 0.9 to 0.05 over 200 steps, then 0.05. $\Delta$: against AdaOPD, mean of the per-seed differences. Loop: longest run of training steps in which at least half of the rollouts reach the length limit. Single-seed fixes of OPD: \cref{tab:ablation_more}.}
\label{tab:ablation}
\end{wraptable}

\noindent\textbf{Ablation: schedule of $\mu_s$.} \cref{tab:ablation} changes one component of AdaOPD at a time (details in \cref{app:analysis}). The timing of SFT, more than its total weight, prevents the collapse: with $\mu_s$ held at AdaOPD's mean value (\nMuMeanSfive), the student still loops for \nConstmuLoop{} steps at the start of training before it recovers. A preset schedule must specify when SFT ends. CHORD's cosine over all 300 steps keeps imitating long after the gap has come down and ends lower on both test sets. A cosine over 100 steps is close to AdaOPD in this setting ($\Delta=\nCosHundredD$), but moved unchanged to the two-teacher setting and to the trained student it leaves AdaOPD ahead by $\nSsixCosD$ and $\nSnineCosD$ (\cref{app:sched}). With a cosine over 50 steps or the schedule of CHORD's authors, one seed in three collapses at test time. The step at which AdaOPD's own trade-off weight falls below 0.3 differs between seeds and settings: \nMuLowLo--\nMuLowHi{} here, \nSsixMuLow{} with two teachers and \nSnineMuLow{} for the trained student (\cref{fig:settings}).

\noindent\textbf{Ablation: signal behind $\mu_s$.} How the gap is measured matters less. Measuring it over all tokens instead of fresh ones, removing the moving average, or moving $\tau$ between 0.5 and 1.5 nats changes little and never brings the loop back (\cref{app:rescue,fig:tau}). Replacing the gap with the reverse KL to the image-conditioned teacher, which adds the visual evidence back to the signal, gives SFT more weight and lowers IU X-ray 1/RadCliQ on every seed.

\section{Conclusion}
\label{sec:conclusion}

On-policy distillation from a specialist medical VLM can collapse into repetition. We traced the collapse to a gap in language between teacher and student, which one image-free teacher pass separates from the visual evidence in OPD's advantage. AdaOPD measures this gap at every step and sets from it how much of the step imitates the teacher's outputs. It gives the best MIMIC-CXR reports in every setting with the report teacher and trains exactly as OPD when the teacher is close. The same probe, run before training, indicates within a quarter of an hour whether SFT on a teacher's outputs is needed.

\noindent\textbf{Limitations.} Per-token OPD requires teachers that share the student's tokenizer, and both of our students come from one model family. The threshold $\tau$ is a hyperparameter selected on validation (\cref{app:tau}): the 2B student keeps the default of 1 nat in both tasks, and the 4B student prefers $\tau=0$. Another teacher may need another value, and a gap below $\tau$ before training indicates, but does not guarantee, that OPD needs no SFT. With several teachers, a single $\mu_s$ weights the whole OPD term; per-teacher weights are a natural extension.

\bibliographystyle{ieeenat_fullname}
\bibliography{main}

\clearpage
\appendix
\renewcommand{\thesection}{S\arabic{section}}
\renewcommand{\thefigure}{S\arabic{figure}}
\renewcommand{\thetable}{S\arabic{table}}
\renewcommand{\theequation}{S\arabic{equation}}
\renewcommand{\thealgorithm}{S\arabic{algorithm}}
\setcounter{figure}{0}\setcounter{table}{0}\setcounter{equation}{0}
\makeatletter
\renewcommand{\theHsection}{S\arabic{section}}
\renewcommand{\theHfigure}{S\arabic{figure}}
\renewcommand{\theHtable}{S\arabic{table}}
\renewcommand{\theHequation}{S\arabic{equation}}
\def\theHalgorithm{S\arabic{algorithm}}  %
\makeatother
\raggedbottom
\setlength{\emergencystretch}{1em}
\newcommand{\suppsec}[1]{\par\noindent\makebox[1.8em][r]{\ref{#1}}\hskip 0.8em\nameref*{#1}\dotfill\pageref{#1}\par}
\section*{Supplementary Material}
\noindent\textbf{Contents}\par
{\setlength{\parskip}{0.15\baselineskip}
\suppsec{app:theory}
\suppsec{app:probe}
\suppsec{app:atlas}
\suppsec{app:details}
\suppsec{app:data}
\suppsec{app:noise}
\suppsec{app:tau}
\suppsec{app:s5_4b}
\suppsec{app:s9}
\suppsec{app:dyn}
\suppsec{app:s1}
\suppsec{app:sched}
\suppsec{app:rescue}
\suppsec{app:opdfix}
\suppsec{app:analysis}
\suppsec{app:gkd}
\par}

\noindent Sections, figures, tables, equations and the algorithm of this supplement are numbered with the prefix S, as the main text cites them. Numbers without the prefix refer to the main text.
\section*{Overview}

This supplement follows the order of the main text. \cref{app:theory} derives the identities of \cref{sec:opd,sec:gap,sec:updates}, and \cref{app:probe,app:atlas} give the token-level probe and the language gaps of \nAtlasN{} teacher--student pairs. \cref{app:details,app:data,app:noise,app:tau} cover implementation, data, statistics and the selection of $\tau$. \cref{app:s5_4b,app:s9,app:dyn} report the larger student, the trained student and the training dynamics of every report setting. \cref{app:s1,app:sched,app:rescue,app:opdfix} contain the controls behind \cref{sec:analysis}, \cref{app:analysis} gives its analyses in full, and \cref{app:gkd} follows the gap of each method's own samples during training.

\section{Proofs of the Update Analysis}
\label{app:theory}

We prove \cref{prop:token-updates,cor:sampling-feedback} at fixed $(\mathbf{v},\mathbf{c}_t)$, with a finite vocabulary, positive frozen teacher probabilities, and a softmax student. The analysis is local to the parameters that generated the rollouts, before response averaging, with each token receiving only its own advantage. The results concern coefficients in the expected parameter-gradient expansion. Their signs alone do not guarantee a net probability increase or persistent repetition.

Let $\theta_{\mathrm{old}}$ generate the rollouts. Their distribution and stored advantages are held fixed when differentiating the unclipped score-function surrogate
\begin{equation}
\mathcal{L}_{\mathrm{score}}(\theta)=-\mathbb{E}_{\mathbf{x}}\mathbb{E}_{\mathbf{y}\sim\pi_{\theta_{\mathrm{old}}}(\cdot\mid\mathbf{x})}\Big[\frac{1}{|\mathbf{y}|}\sum_{t=1}^{|\mathbf{y}|}A_t\log\pi_\theta(y_t\mid\mathbf{v},\mathbf{c}_t)\Big].
\label{eq:opd_loss}
\end{equation}
The implemented $\mathcal{L}_{\mathrm{OPD}}$ applies GRPO clipping. The per-token identity below holds at $\theta=\theta_{\mathrm{old}}$, where the importance ratio is one, before applying the length-dependent weight in \cref{eq:opd_loss}.

\begin{proof}[Proof of \cref{prop:token-updates}]
Since the teacher is fixed and $\sum_y\nabla_\theta\pi_\theta^t(y)=0$,
\begin{equation}
\begin{aligned}
\nabla_\theta D_t
&=\sum_y\nabla_\theta\pi_\theta^t(y)\big(\ell_t(y)+1\big)\\
&=\sum_y\pi_\theta^t(y)\ell_t(y)\nabla_\theta\log\pi_\theta^t(y).
\end{aligned}
\label{eq:rklproof}
\end{equation}
At $\theta=\theta_{\mathrm{old}}$, the stored $A_t=-\ell_t(y_t)$ makes the expected per-token loss gradient equal to \cref{eq:rklproof}. Clipping is inactive at ratio one, so the expected OPD descent direction is $-\nabla_\theta D_t$.

The score identity $\sum_y\pi_\theta^t(y)\nabla_\theta\log\pi_\theta^t(y)=0$ allows us to subtract the fixed-prefix mean penalty. Thus
\begin{equation*}
-\nabla_\theta D_t=\sum_y\pi_\theta^t(y)\big(D_t-\ell_t(y)\big)\nabla_\theta\log\pi_\theta^t(y).
\end{equation*}
Substituting $\ell_t(y)=g_t(y)-e_t(y)$ and $D_t=G_t-E_t$ proves the second line of \cref{eq:dopd}. Since $\pi_\phi^t$ is fixed, differentiation of its finite expectation gives
\begin{equation*}
\nabla_\theta\mathbb{E}_{y\sim\pi_\phi^t}[\log\pi_\theta^t(y)]=\sum_y\pi_\phi^t(y)\nabla_\theta\log\pi_\theta^t(y),
\end{equation*}
which is \cref{eq:dsft}. A point mass on the greedy target $y_t$ gives $\nabla_\theta\log\pi_\theta^t(y_t)$.

For a softmax student, differentiating with respect to a candidate's output logit gives OPD direction $\pi_\theta^t(y)(D_t-\ell_t(y))$ and teacher-sampled SFT direction $\pi_\phi^t(y)-\pi_\theta^t(y)$. The selected greedy target has logit direction $1-\pi_\theta^t(y_t)$. These are local coordinate directions, with all other logits held fixed.
\end{proof}

\begin{proof}[Proof of \cref{cor:sampling-feedback}]
With the teacher fixed, $C:=\max_{y'}[-\log\pi_\phi^t(y')]<\infty$ bounds $D_t$ because $\sum_{y'}\pi_\theta^t(y')\log\pi_\theta^t(y')\le0$. Hence $0\le D_t\le C$ and
\begin{equation*}
\begin{aligned}
\left|\pi_\theta^t(y)\big(D_t-\ell_t(y)\big)\right|
&\le\pi_\theta^t(y)|\log\pi_\theta^t(y)|+\pi_\theta^t(y)\big(C+|\log\pi_\phi^t(y)|\big)\\
&\longrightarrow0\qquad\text{as }\pi_\theta^t(y)\to0.
\end{aligned}
\end{equation*}
The SFT target weights $\pi_\phi^t(y)$, or one for the selected greedy target, do not depend on $\pi_\theta^t(y)$.

For a repeated continuation, $\pi_\theta^t(y)\le1$ gives
\begin{equation*}
\ell_t(y)=\log\pi_\theta^t(y)-\log\pi_\phi^t(y)\le-\log\pi_\phi^t(y).
\end{equation*}
Thus $D_t>-\log\pi_\phi^t(y)$ implies $\ell_t(y)<D_t$ and a positive OPD coefficient in \cref{eq:dopd}. The additional equality $\pi_\phi^t(y)=\pi_\phi(y\mid\mathbf{c}_t)$ gives $e_t(y)=0$. This is the direct image term for $y$. The centered coefficient can still depend on other candidates through $E_t$.
\end{proof}

\Needspace{29\baselineskip}
\section{Token Classes of the Gap Probe}
\label{app:probe}
\begin{wraptable}{r}{0.45\textwidth}
\centering
\small
\resizebox{\linewidth}{!}{\begin{tabular}{lcccc}\toprule
Token class & Share (\%) & $A$ & $e$ & $g$ \\
\midrule
\multicolumn{5}{l}{\emph{Base student, report teacher}} \\
\quad fresh & 94.8 & $-3.49$ & $-0.44$ & $+3.05$ \\
\quad repeated 4-gram & 4.1 & $-0.39$ & $-0.10$ & $+0.30$ \\
\quad after teacher's end & 0.7 & $-5.25$ & $-0.62$ & $+4.63$ \\
\quad end token & 0.5 & $+0.34$ & $+0.01$ & $-0.33$ \\
\multicolumn{5}{l}{\emph{After offline KD (150 steps)}} \\
\quad fresh & 95.0 & $-2.17$ & $-0.46$ & $+1.71$ \\
\quad repeated 4-gram & 3.4 & $-0.70$ & $-0.11$ & $+0.59$ \\
\quad after teacher's end & 0.1 & $-10.57$ & $-1.70$ & $+8.86$ \\
\quad end token & 1.4 & $-1.26$ & $-0.77$ & $+0.49$ \\
\multicolumn{5}{l}{\emph{After two-stage (150 + 150 steps)}} \\
\quad fresh & 93.4 & $-1.54$ & $-0.37$ & $+1.18$ \\
\quad repeated 4-gram & 5.0 & $-1.57$ & $-0.37$ & $+1.20$ \\
\quad after teacher's end & $<$0.1 & $-8.59$ & $-3.51$ & $+5.08$ \\
\quad end token & 1.6 & $-1.87$ & $-1.08$ & $+0.79$ \\
\multicolumn{5}{l}{\emph{After OPD (50 steps)}} \\
\quad fresh & 37.2 & $-2.65$ & $-0.56$ & $+2.09$ \\
\quad repeated 4-gram & 62.1 & $-0.83$ & $-0.26$ & $+0.57$ \\
\quad end token & 0.8 & $-2.04$ & $+0.35$ & $+2.39$ \\
\multicolumn{5}{l}{\emph{Base student, VQA teacher}} \\
\quad fresh & 92.9 & $-0.54$ & $+0.11$ & $+0.64$ \\
\quad repeated 4-gram & 6.8 & $-0.18$ & $+0.01$ & $+0.19$ \\
\quad end token & 0.2 & $-0.05$ & $+0.03$ & $+0.09$ \\
\bottomrule
\end{tabular}
}
\caption{Token classes of the gap probe (student samples at temperature 1, 128 training prompts): share of the tokens, advantage $A$, visual evidence $e$ and language gap $g=e-A$, in nats per token, for the report teacher at four points of training and for the VQA teacher. A class without tokens is omitted.}
\label{tab:tokens}
\end{wraptable}
The probe draws two responses per prompt from the student, one at temperature 1 and one greedy, for 128 training prompts, and scores every response token with teacher and student, with and without the image. A token is \emph{fresh} if it does not complete a 4-gram already present in the same response, \emph{repeat} otherwise. Tokens after the point where the teacher would have ended the response (the teacher's probability of the end of sequence above 0.5) are counted separately, as is the end token itself. \cref{tab:tokens} lists, per class, the share of the sampled tokens, the advantage $A$, the visual evidence $e$ and the language gap $g=e-A$ (\cref{eq:split}). For the base student and the report teacher, a fresh token receives an advantage of $\nAdvFresh$ and a repeated one $\nAdvRepeat$, and almost all of the difference is in $g$. Offline KD narrows the difference and the two-stage recipe removes it, which is why OPD no longer loops after a stage of imitation. After 50 steps of plain OPD, most sampled tokens repeat. With the VQA teacher, fresh and repeated tokens differ by a fraction of a nat.

\wrapclear
\section{Language-Gap Atlas}
\label{app:atlas}
\begin{figure}[H]
\begin{minipage}[c]{0.6\linewidth}
\includegraphics[width=\linewidth]{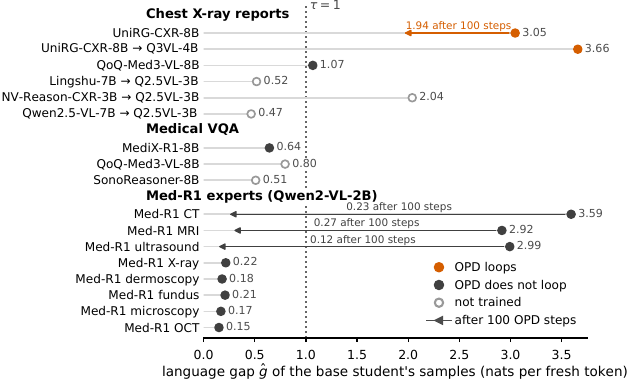}
\end{minipage}\hfill
\begin{minipage}[c]{0.37\linewidth}
\caption{\textbf{Language-gap atlas} (\cref{tab:atlas}, sampled column). Color: outcome of OPD where we trained it (\cref{sec:analysis}); arrows: gap of the student's own samples after 100 OPD steps, where probed. A large gap at the start does not make OPD loop; a large gap that persists does.}
\label{fig:atlas}
\end{minipage}
\end{figure}

We ran the probe of \cref{app:probe} on \nAtlasN{} teacher--student pairs (\cref{tab:atlas}; 128 training prompts per pair, 32 per Med-R1 expert). A gap above 2 nats appears only for narrow specialists: UniRG-CXR, with either student size, Med-R1's experts for CT, MRI and ultrasound, and the chest X-ray reasoning model NV-Reason-CXR~\cite{nvreasoncxr} (\nGapNvr, student Qwen2.5-VL-3B, its base model). We do not distill from NV-Reason-CXR: it answers our report prompt with a reasoning trace rather than a report and is below its own base student on MIMIC-CXR (1/RadCliQ \nNvrTeacher{} against \nNvrBase). General medical models stay at most \nAtlasGeneralHi{} from the student even on the report task (QoQ-Med3~\cite{dai2025qoq}, Lingshu~\cite{xu2025lingshu}), as does a general model of the same family (Qwen2.5-VL-7B~\cite{bai2025qwen25vl}); so do the reasoning-VQA teachers, including the ultrasound model SonoReasoner~\cite{sonoreasoner}. Within one task (reports) and within one family (Med-R1's experts, all trained from the same base model), the gap in these pairs follows how specialized the teacher's writing is. The visual evidence is at most \nAtlasEviMax{} nats in magnitude in every pair. Where we trained with OPD (\cref{fig:atlas}), it looped with UniRG-CXR, whose gap stays above $\tau$ after 100 steps; the gaps of Med-R1's far experts close within 100 steps.

\begin{table}[H]
\centering
\small
\begin{tabular}{llccc}\toprule
Teacher & Student & $\hat g$ (sampled) & $\hat g$ (greedy) & $\bar e$ (sampled) \\
\midrule
\multicolumn{5}{l}{\emph{Chest X-ray reports (MIMIC-CXR training studies)}} \\
\quad UniRG-CXR-8B & Qwen3-VL-2B & \textbf{3.05} & 3.04 & $-0.44$ \\
\quad UniRG-CXR-8B & Qwen3-VL-4B & \textbf{3.66} & 3.69 & $-0.52$ \\
\quad QoQ-Med3-VL-8B & Qwen3-VL-2B & \textbf{1.07} & 1.03 & $+0.18$ \\
\quad Lingshu-7B & Qwen2.5-VL-3B & 0.52 & 0.37 & $-0.19$ \\
\quad NV-Reason-CXR-3B & Qwen2.5-VL-3B & \textbf{2.04} & 1.29 & $-0.10$ \\
\quad Qwen2.5-VL-7B (general) & Qwen2.5-VL-3B & 0.47 & 0.41 & $+0.07$ \\
\multicolumn{5}{l}{\emph{Medical VQA}} \\
\quad MediX-R1-8B, PMC-VQA & Qwen3-VL-2B & 0.64 & 0.75 & $+0.11$ \\
\quad QoQ-Med3-VL-8B, PMC-VQA & Qwen3-VL-2B & 0.80 & 0.76 & $+0.12$ \\
\quad SonoReasoner-8B, ultrasound & Qwen3-VL-2B & 0.51 & 0.64 & $+0.04$ \\
\multicolumn{5}{l}{\emph{Med-R1 modality experts (OmniMedVQA)}} \\
\quad Med-R1 CT & Qwen2-VL-2B & \textbf{3.59} & 3.70 & $-0.05$ \\
\quad Med-R1 MRI & Qwen2-VL-2B & \textbf{2.92} & 3.09 & $-0.03$ \\
\quad Med-R1 ultrasound & Qwen2-VL-2B & \textbf{2.99} & 4.38 & $-0.16$ \\
\quad Med-R1 X-ray & Qwen2-VL-2B & 0.22 & 0.32 & $+0.13$ \\
\quad Med-R1 dermoscopy & Qwen2-VL-2B & 0.18 & 0.27 & $+0.10$ \\
\quad Med-R1 fundus & Qwen2-VL-2B & 0.21 & 0.29 & $+0.11$ \\
\quad Med-R1 microscopy & Qwen2-VL-2B & 0.17 & 0.32 & $+0.08$ \\
\quad Med-R1 OCT & Qwen2-VL-2B & 0.15 & 0.22 & $+0.08$ \\
\bottomrule
\end{tabular}

\caption{Language gap $\hat g$ of the base student (nats per fresh token) under each teacher, on the student's samples at temperature 1 and on its greedy responses, and the teacher's mean visual evidence $\bar e$ on the sampled fresh tokens. Bold: $\hat g>\tau$. Teacher and student share a tokenizer in every pair.}
\label{tab:atlas}
\end{table}

\section{Implementation Details}
\label{app:details}

The code, the training configurations and the evaluation scripts will be released.\par\nopagebreak

\begin{table}[H]
\centering
\small
\begin{tabular}{lll}
\toprule
Method & Signal on own samples & Trade-off weight $\mu_s$ \\
\midrule
Offline KD (SeqKD)~\cite{kim2016seqkd} & -- & 1 \\
OPD~\cite{tm2025opd,ma2026mopd} & sampled token & 0 \\
GKD~\cite{agarwal2024gkd} & top-20 divergence & 0 \\
CHORD~\cite{zhang2025chord} & sampled token & cosine, $1\to0$ \\
CHORD-$\varphi$~\cite{zhang2025chord} & sampled token & 0.1, token weights $\pi_\theta^t(y)(1-\pi_\theta^t(y))$ \\
Two-stage & sampled token & 1, then 0 at a fixed step \\
AdaOPD (ours) & sampled token & measured gap, \cref{eq:musched} \\
\bottomrule
\end{tabular}
\caption{Student-rollout supervision and SFT on teacher outputs. GKD replaces the OPD term in \cref{eq:mu} with a top-20 divergence. Label SFT uses reference reports as $\mathcal{R}$.}
\label{tab:framework}
\end{table}

\begin{table}[H]
\centering
\small
\resizebox{\linewidth}{!}{\begin{tabular}{lll}
\toprule
 & Report generation / two teachers & Reasoning VQA \\
\midrule
Student & \multicolumn{2}{l}{Qwen3-VL-2B-Instruct, full fine-tuning, frozen vision tower, bf16, DeepSpeed ZeRO-2} \\
Teachers & UniRG-CXR-8B (+ MediX-R1-8B) & MediX-R1-8B \\
Teacher serving & \multicolumn{2}{l}{vLLM, bf16, sampled-token (OPD) or top-20 (GKD) log-probabilities; one server per teacher} \\
Optimizer steps & \multicolumn{2}{l}{300, 64 sequences per step (on-policy: 64 prompts $\times$ 1 sample)} \\
Learning rate & $5{\cdot}10^{-6}$, constant, no warm-up & $10^{-6}$, constant, no warm-up \\
Response limit & 512 tokens (2{,}048 with two teachers) & 2{,}048 tokens \\
Rollouts & \multicolumn{2}{l}{vLLM colocated with the student (30\% of GPU memory), temperature 1} \\
OPD & \multicolumn{2}{l}{Surrogate \cref{eq:opd_loss}, GRPO clipping $\epsilon_{\mathrm{clip}}=0.2$, advantage \cref{eq:adv}, no reference KL} \\
GKD & \multicolumn{2}{l}{generalized JSD, $\beta=0.5$, teacher top-20, always on-policy} \\
CHORD / two-stage & \multicolumn{2}{l}{$\mu_s$: cosine 1 $\to$ 0 over 300 steps / offline KD 150 steps then OPD 150 steps} \\
AdaOPD & \multicolumn{2}{l}{$\tau$ selected on validation (\cref{tab:tauval}), EMA 0.9, $\bar g_0$ = first estimate; SFT micro-batch 4 per GPU (64 per step)} \\
Hardware & \multicolumn{2}{l}{4$\times$A40 per run (2 student, 2 teacher); every compared run and every evaluation on A40} \\
\bottomrule
\end{tabular}}
\caption{Training configuration. All methods of a setting share every value; seeds fix both initialization noise and data order.}
\label{tab:hparams}
\end{table}

\noindent\textbf{Several teachers.} For $K$ frozen teachers $\{\pi_k\}_{k=1}^K$, use $\pi_{k(\mathbf{x})}$ as the teacher $\pi_\phi$ for prompt $\mathbf{x}$. We measure each teacher's initial gap $\hat g_{k,0}$ on samples of the initial student. Only outputs from teachers with $\hat g_{k,0}>\tau$ enter the SFT set. At each training step, one shared $\mu_s$ is computed from the pooled fresh-token gaps of the selected teachers and weights the full OPD term. If none qualifies, the SFT set is empty and training reduces to OPD.

\cref{alg:adaopd} gives the multi-teacher training procedure. A token is fresh if it does not complete a 4-gram that occurred earlier in the same response. At each step, we pool $g_t(y_t)$ over the fresh tokens from selected teachers' rollouts to obtain $\hat g_s$. We initialize $\bar g_0=\hat g_0$ and update $\bar g_s=0.9\bar g_{s-1}+0.1\hat g_s$ thereafter. This filtering limits the influence of repetitions on the gap measurement.

\begin{algorithm}[H]
\caption{AdaOPD}
\label{alg:adaopd}
\small
\begin{algorithmic}[1]
\Require student $\pi_\theta$, frozen teachers $\{\pi_k\}_{k=1}^{K}$, training prompts $\mathbf{x}=(\mathbf{v},\mathbf{q})$ with tasks $k(\mathbf{x})$, threshold $\tau$, number of steps $S$
\State Measure the initial gap $\hat g_{k,0}$ of every teacher on samples of the initial student
\State $\mathcal{R}\gets$ greedy outputs of the teachers with $\hat g_{k,0}>\tau$
\If{$\mathcal{R}=\emptyset$}
\State Run OPD for $S$ steps and return
\EndIf
\For{$s=0,1,\dots,S-1$}
\State Sample a batch of prompts and one rollout $\mathbf{y}\sim\pi_\theta(\cdot\mid\mathbf{x})$ for each
\State Query the teacher $k=k(\mathbf{x})$ for $\log\pi_k(y_t\mid\mathbf{v},\mathbf{c}_t)$ and $\log\pi_k(y_t\mid\mathbf{c}_t)$ \Comment{with and without the image}
\State $A_t\gets\sg\big[\log\pi_k(y_t\mid\mathbf{v},\mathbf{c}_t)-\log\pi_\theta(y_t\mid\mathbf{v},\mathbf{c}_t)\big]$ \Comment{advantage, \cref{eq:adv}}
\State $g_t(y_t)\gets\log\pi_\theta(y_t\mid\mathbf{v},\mathbf{c}_t)-\log\pi_k(y_t\mid\mathbf{c}_t)$ \Comment{language gap, \cref{eq:split}}
\State $\hat g_s\gets$ mean of $g_t(y_t)$ over fresh tokens from the selected teachers' rollouts
\State $\bar g_s\gets\hat g_s$ if $s=0$, else $0.9\,\bar g_{s-1}+0.1\,\hat g_s$
\State $\mu_s\gets\operatorname{clip}\big((\bar g_s-\tau)/\max(\bar g_0-\tau,\,1),\,0,\,1\big)$ \Comment{trade-off weight, \cref{eq:musched}}
\State Take a gradient step on $(1-\mu_s)\,\mathcal{L}_{\mathrm{OPD}}+\mu_s\,\mathcal{L}_{\mathrm{SFT}}$, with $\mathcal{L}_{\mathrm{SFT}}$ on a batch from $\mathcal{R}$ \Comment{objective, \cref{eq:mu}}
\EndFor
\end{algorithmic}
\end{algorithm}

\section{Data}
\label{app:data}
MIMIC-CXR is used under its PhysioNet credentialed-access license. All MIMIC-CXR numbers in this paper are aggregates; the only report text shown for a MIMIC-CXR study is the student's training rollout in \cref{fig:loopex}. Images are resized once (512$\times$512 for reports, longest side 896 for VQA) so that student, teacher and evaluation see identical pixels.

\noindent\textbf{Report prompts.} Training and test prompts use UniRG-CXR's findings-and-impression template, with the image after the first sentence and a context line omitted when the field is empty:
\begin{quote}\small\ttfamily
This is a radiology report generation task. Here is the context: <image>\\
Indication: \{indication\}\\
Comparison: \{comparison\}\\
Given the image and the context, directly provide the report in the following format:\\
Findings: [write the findings] Impression: [write the impression]\\
Now write the report in the format above.
\end{quote}
For the 20{,}000 training studies (official MIMIC-CXR training split, one frontal image each), indication (joined with the history field) and comparison come from the study's report via the official section parser. The test sets are ReXrank's~\cite{rexrank}: MIMIC-CXR test, of which we score the 1{,}624 studies whose reference has both findings and impression, and IU X-ray test (590 studies from Indiana University), with ReXrank's key frontal image. ReXrank's context also lists age and gender, which MIMIC-CXR reports do not contain; we keep only indication and comparison, as in training. Metrics are computed on the full ``Findings: \dots{} Impression: \dots'' text.

\noindent\textbf{VQA prompts.} Every question, in training and at test, is followed by ``Reason step by step, then give the letter of the correct option inside \texttt{<answer></answer>} tags.'' Training uses 20{,}000 PMC-VQA (v2) training questions (10{,}000 with two teachers). The test sets are a fixed sample of 1{,}000 PMC-VQA v2 test questions, all 1{,}581 single-image questions of MedXpertQA MM, and the 136 single-image questions with at most five options of MMMU's validation split in the health-and-medicine subjects. We take the option letter from the last answer tags (or, without them, from the end of the response) and report accuracy over all questions; a response without a recognizable option counts as wrong.

\noindent\textbf{SFT data with two teachers.} The baselines that imitate both teachers use the teachers' outputs on the 10{,}000 training prompts of each task (\cref{sec:setup}). The methods that imitate only the report teacher, AdaOPD and the report-only variants of CHORD and two-stage training in \cref{tab:s6}, take its outputs from the 20{,}000 studies of the one-teacher setting, so these three are compared on the same SFT data.

\section{Seeds and Statistical Comparisons}
\label{app:noise}
\begin{figure*}[h]
\centering
\includegraphics[width=\textwidth]{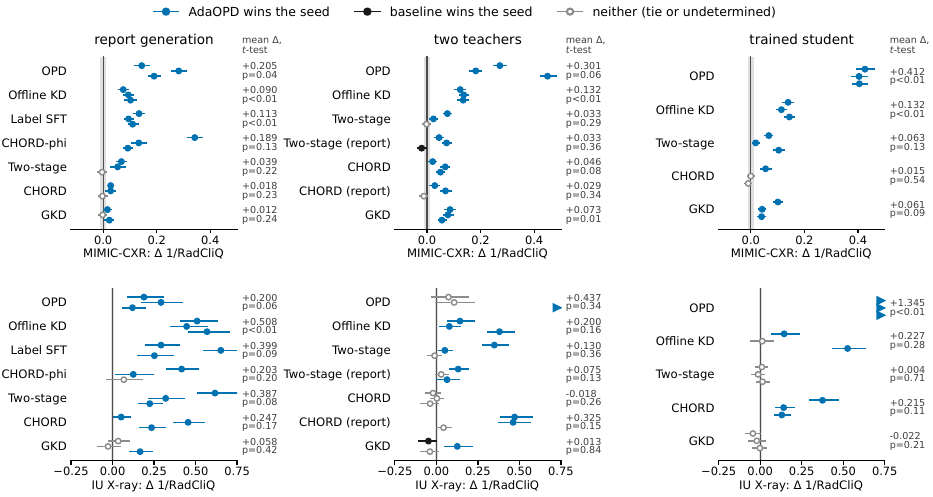}
\caption{\textbf{Per-seed paired comparisons} behind the results of \cref{sec:results}: difference in 1/RadCliQ between AdaOPD and each baseline trained with the same seed (marks: seeds 42, 2 and 3 from bottom to top), with the 95\% interval of a paired bootstrap over test patients (MIMIC-CXR) or studies (IU X-ray). Gray band: the tie zone of $\pm 0.01$; arrows: differences beyond the axis. Right of each panel: mean difference over the seeds and a paired $t$-test over the three per-seed differences (two degrees of freedom), which, unlike the intervals, includes training randomness.}
\label{fig:forest}
\end{figure*}

Every method is trained with three seeds, and all compared runs and all evaluations use one GPU type (\cref{tab:hparams}). The tables report the mean and standard deviation over seeds. A bootstrap interval over the test set measures the sampling of test cases, not the randomness of training, so we do not rest a comparison on one interval: we compare methods seed by seed and report the mean difference over seeds next to the per-seed intervals (\cref{fig:forest}).

\noindent\textbf{Per-seed comparisons.} For each seed and each baseline we bootstrap the paired difference to AdaOPD over test patients (questions for VQA; 1{,}000 resamples). A seed is a \emph{win} (\emph{loss}) when the 95\% interval excludes zero in favor of (against) AdaOPD; these are the differences that the main text calls significant. A seed is a \emph{tie} when the interval contains zero and the difference is below 0.01 in 1/RadCliQ (0.5 points for the other metrics), and \emph{undetermined} when the interval contains zero and the difference is larger. \cref{fig:forest} shows every per-seed interval of the three report settings.

\section{Selecting the Threshold}
\label{app:tau}
AdaOPD's default threshold is $\tau=1$ nat, above both teachers' measured gaps on their own samples. We select $\tau$ per setting on a validation split that no method is tested on. For report generation it is the 500 studies of the official MIMIC-CXR validate split (findings and impression, 1/RadCliQ); for reasoning VQA it is 1{,}000 PMC-VQA training questions that are not among the 20{,}000 training prompts and whose figures none of those prompts uses (one question per figure). The grid and the rule were fixed before any validation result. Each value is trained with the first two (4B student, VQA) or three (2B student) seeds of its setting. The highest validation mean wins, and $\tau=1$ is kept unless another value is better by more than 0.01 in 1/RadCliQ or one point of accuracy. On VQA, $\tau=1$ lies above the teacher's gap (\nGapVQA{} nats), so AdaOPD is OPD, the runs of \cref{tab:s2}. For the 4B student of \cref{app:s5_4b}, the rule selects $\tau=0$, the edge of its first grid; one more value, $\tau=-0.5$ (SFT that stays active when the gap is closed), was added afterwards under the same rule and is lower. \cref{tab:tauval} lists the validation means; test results at the values not selected appear only as ablations (\cref{tab:ablation}). On the 2B student's test seeds, $\tau=0.5$ keeps SFT active to the end ($\mu_s=\nLoFiveMuLate$ over the last 50 steps, against \nMmedMuLate{} with $\tau=1$; seed 42) and ends level with $\tau=1$. With $\tau=1.5$, AdaOPD stops SFT at step \nLoFifteenZero{} and ends \nLoFifteenDrop{} lower on MIMIC-CXR, level on IU X-ray.

\begin{table}[H]
\centering
\small
\resizebox{\linewidth}{!}{\begin{tabular}{llc cccccc c}\toprule
Setting & Validation metric & Seeds & $\tau=-0.5$ & $\tau=0$ & $\tau=0.3$ & $\tau=0.5$ & $\tau=1$ & $\tau=1.5$ & Selected \\
\midrule
Report generation, 2B student & 1/RadCliQ & 3 & -- & -- & -- & 1.380 & \textbf{1.386} & 1.363 & $1$ \\
Report generation, 4B student & 1/RadCliQ & 2 & 1.409 & \textbf{1.424} & -- & 1.402 & 1.397 & -- & $0$ \\
Long-reasoning VQA & PMC-VQA acc. & 2 & -- & -- & 44.9 & -- & \textbf{46.9} & -- & $1$ \\
\bottomrule
\end{tabular}
}
\caption{\textbf{Threshold selection.} Validation mean over the selection seeds for each value of $\tau$ in the setting's grid (--: not in the grid); the selected value in bold.}
\label{tab:tauval}
\end{table}

\begin{figure}[H]
\centering
\includegraphics[width=\textwidth]{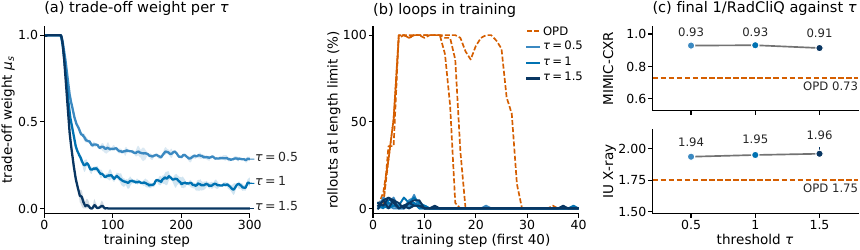}
\caption{\textbf{The threshold $\tau$ as a trend} (report generation, one teacher, three seeds). (a) Trade-off weight $\mu_s$ during training, one curve per threshold (seed mean; band: seed range). (b) Share of a step's rollouts that reach the length limit over the first 40 steps, one line per seed. (c) Final 1/RadCliQ on MIMIC-CXR (top) and IU X-ray (bottom) against $\tau$ (seed mean; bar: seed range). Dashed: OPD.}
\label{fig:tau}
\end{figure}

\noindent\textbf{The threshold as a curve.} \cref{fig:tau} plots the three thresholds of the 2B student in the one-teacher setting, three seeds each. The threshold sets how early and how far the trade-off weight falls (a) but not whether the student loops: at no threshold do half of a step's rollouts reach the length limit (at most \nTauTwoPeak) (b), and every threshold ends above OPD on both test sets in the seed mean (c).

\section{A Larger Student}
\label{app:s5_4b}
We repeat report generation with Qwen3-VL-4B-Instruct as the student, with the teacher, data, steps, learning rate and response limit of \cref{tab:s5}. Full fine-tuning of the 4B student with colocated rollouts does not fit on A40 GPUs, so every 4B run is trained on one node with four H100 GPUs; the evaluations stay on A40. The 4B student is farther from the report teacher in language than the 2B student (\cref{tab:atlas}), and OPD collapses into repetition again: its rollouts reach the length limit for \nBFourOpdLoopLo--\nBFourOpdLoopHi{} consecutive steps on each of its \nBFourOpdN{} seeds (\cref{fig:settings}), and the majority of its greedy MIMIC-CXR reports reach the limit (Trunc.\ in \cref{tab:s5_4b}). AdaOPD, with $\tau=0$ selected on validation (\cref{tab:tauval}), does not loop on any seed. It has the best MIMIC-CXR mean in 1/RadCliQ, RadGraph and CheXbert-5 and the fewest truncated reports. Seed by seed it is level with GKD and CHORD, the strongest baselines (one win, one tie and one loss against each), and wins all three seeds against the two-stage recipe; a run takes \nBFourWallMmed{} hours against \nBFourWallGkd{} for GKD. On IU X-ray it is level with CHORD and below GKD. CHORD-$\varphi$ loops as with the 2B student (\nBFourPhiLoopLo--\nBFourPhiLoopHi{} consecutive steps) and ends at \nBFourPhi{} on MIMIC-CXR, below CHORD on every seed.

\begin{table}[H]
\centering
\small
\resizebox{\textwidth}{!}{\begin{tabular}{lc ccccc ccc c}\toprule
& & \multicolumn{5}{c}{MIMIC-CXR (ReXrank test)} & \multicolumn{3}{c}{IU X-ray (external)} & \\\cmidrule(lr){3-7}\cmidrule(lr){8-10}
Method & Seeds & 1/RadCliQ & RadGraph & RaTE & CheXbert-5 & GREEN & 1/RadCliQ & RadGraph & RaTE & Trunc.\ (\%)\\
\midrule
\rowcolor{gray!12}General student (Qwen3-VL-4B) & -- & 0.688 & 12.2 & 52.2 & 35.3 & 23.4 & 0.816 & 12.6 & 54.4 & 0.7 \\
\rowcolor{gray!12}Specialized teacher (UniRG-CXR-8B) & -- & 1.278 & 29.7 & 63.9 & 65.6 & 40.4 & 3.228 & 37.6 & 70.9 & 0.0 \\
\midrule
Offline KD~\cite{kim2016seqkd} & 3 & 0.898{\scriptsize$\pm$0.010} & 21.7{\scriptsize$\pm$0.2} & 58.1{\scriptsize$\pm$0.2} & 46.2{\scriptsize$\pm$3.1} & 31.5{\scriptsize$\pm$0.3} & 1.442{\scriptsize$\pm$0.038} & 25.0{\scriptsize$\pm$0.5} & 65.9{\scriptsize$\pm$0.6} & 2.8{\scriptsize$\pm$1.0} \\
OPD~\cite{tm2025opd,ma2026mopd} & 3 & 0.525{\scriptsize$\pm$0.156} & 13.4{\scriptsize$\pm$4.7} & 50.7{\scriptsize$\pm$6.3} & 31.2{\scriptsize$\pm$7.9} & 18.2{\scriptsize$\pm$5.5} & 1.243{\scriptsize$\pm$0.715} & 26.4{\scriptsize$\pm$1.6} & 65.4{\scriptsize$\pm$3.4} & 66.9{\scriptsize$\pm$27.7} \\
GKD~\cite{agarwal2024gkd} & 3 & 0.923{\scriptsize$\pm$0.022} & 22.0{\scriptsize$\pm$0.2} & 58.6{\scriptsize$\pm$1.0} & 43.9{\scriptsize$\pm$6.4} & 30.6{\scriptsize$\pm$0.3} & 1.785{\scriptsize$\pm$0.114} & 28.0{\scriptsize$\pm$0.3} & 67.1{\scriptsize$\pm$0.8} & 1.1{\scriptsize$\pm$1.8} \\
CHORD~\cite{zhang2025chord} (fixed schedule) & 3 & 0.908{\scriptsize$\pm$0.037} & 22.0{\scriptsize$\pm$0.9} & \textbf{59.7}{\scriptsize$\pm$0.7} & 52.9{\scriptsize$\pm$8.4} & \textbf{32.2}{\scriptsize$\pm$0.2} & 1.666{\scriptsize$\pm$0.148} & 27.1{\scriptsize$\pm$1.4} & 67.6{\scriptsize$\pm$0.5} & 3.9{\scriptsize$\pm$3.6} \\
CHORD-$\varphi$~\cite{zhang2025chord} (authors' best variant) & 3 & 0.746{\scriptsize$\pm$0.066} & 19.2{\scriptsize$\pm$1.2} & 56.7{\scriptsize$\pm$1.0} & 32.4{\scriptsize$\pm$1.5} & 25.0{\scriptsize$\pm$3.0} & \textbf{1.890}{\scriptsize$\pm$0.061} & \textbf{28.4}{\scriptsize$\pm$0.1} & \textbf{68.2}{\scriptsize$\pm$0.1} & 21.2{\scriptsize$\pm$13.1} \\
Two-stage (offline KD $\rightarrow$ OPD) & 3 & 0.882{\scriptsize$\pm$0.008} & 21.1{\scriptsize$\pm$0.3} & 58.6{\scriptsize$\pm$0.5} & 44.0{\scriptsize$\pm$7.1} & 29.4{\scriptsize$\pm$0.9} & 1.499{\scriptsize$\pm$0.093} & 25.5{\scriptsize$\pm$0.5} & 66.5{\scriptsize$\pm$0.9} & 0.9{\scriptsize$\pm$1.0} \\
AdaOPD (ours, $\tau=0$ selected on validation) & 3 & \textbf{0.934}{\scriptsize$\pm$0.022} & \textbf{22.1}{\scriptsize$\pm$0.8} & 59.3{\scriptsize$\pm$0.6} & \textbf{54.1}{\scriptsize$\pm$0.8} & 30.9{\scriptsize$\pm$0.7} & 1.676{\scriptsize$\pm$0.165} & 27.0{\scriptsize$\pm$1.3} & 67.2{\scriptsize$\pm$0.5} & \textbf{0.5}{\scriptsize$\pm$0.6} \\
\bottomrule
\end{tabular}
}
\caption{\textbf{Report generation with the 4B student} (teacher UniRG-CXR-8B, student Qwen3-VL-4B-Instruct). Columns as in \cref{tab:s5}: mean $\pm$ s.d.\ over seeds of the final checkpoint, greedy decoding; best trained method in bold, shaded rows are references.}
\label{tab:s5_4b}
\end{table}

\section{A New Teacher for a Trained Student}
\label{app:s9}
A student already in use is often extended later with a teacher for a new task, for example a specialist model from another hospital. We start from the OPD student of \cref{tab:s2} (Qwen3-VL-2B trained from MediX-R1-8B on reasoning VQA; seed $s$ starts from that setting's seed $s$) and add UniRG-CXR-8B as the report teacher, while MediX-R1-8B stays available so that the student can keep its VQA skill. Data, steps, learning rate, response limit and the configurations of all methods are those of \cref{tab:s6}; only the initial student differs. On this student the report teacher's gap is \nGapSnineNew{} (seed 42), as large as on the base student, and the VQA teacher's is \nGapSnineOld, below $\tau$, so AdaOPD uses only the report teacher's outputs for SFT, as in \cref{tab:s6}. The starting student barely writes reports (1/RadCliQ \nSnineStart; \nSnineTruncStart\% of its MIMIC-CXR reports reach the length limit), so the report skill is new, and its VQA accuracy (\nSninePmcStart{} on PMC-VQA, \nSnineMxpStart{} on MedXpertQA, \nSnineMmmuStart{} on MMMU) is the skill to keep. AdaOPD learns the new skill and keeps the old one (\cref{tab:s9}). OPD does not: its rollouts reach the length limit for \nSnineOpdLoopLo--\nSnineOpdLoopHi{} consecutive training steps on every seed (AdaOPD: none), \nSnineTruncOpd\% of its greedy MIMIC-CXR reports reach the limit, and its 1/RadCliQ (\nSnineOpd) ends below the start's. On MIMIC-CXR AdaOPD has the best mean, \nSnineMmed, against \nSnineChord{} for CHORD, \nSnineGkd{} for GKD, \nSnineTwo{} for the two-stage recipe and \nSnineOffkd{} for offline KD. Seed by seed it wins all three seeds against every baseline but CHORD (at least \nSnineMinGapTwo{} above the two-stage recipe on every seed); against CHORD, the strongest baseline, it has two ties and a win. Its mean VQA accuracy is above the start's on all three benchmarks (\nSninePmcMmed, \nSnineMxpMmed{} and \nSnineMmmuMmed). OPD (\nSninePmcOpd, \nSnineMxpOpd, \nSnineMmmuOpd), GKD (\nSninePmcGkd, \nSnineMxpGkd, \nSnineMmmuGkd), offline KD (\nSninePmcOffkd, \nSnineMxpOffkd, \nSnineMmmuOffkd) and the two-stage recipe (\nSninePmcTwo, \nSnineMxpTwo, \nSnineMmmuTwo) fall below the start on all three. CHORD stays above it on PMC-VQA and MedXpertQA, where it is level with AdaOPD (\nSninePmcChord{} and \nSnineMxpChord; neither method wins a seed), and falls below the start on MMMU (\nSnineMmmuChord). On IU X-ray GKD has the best mean (\nSnineIuGkd{} against \nSnineIuMmed{} for AdaOPD; one tie and two undetermined seeds) and the two-stage recipe is level with AdaOPD (\nSnineIuTwo). AdaOPD wins every seed against CHORD (\nSnineIuChord) and OPD (\nSnineIuOpd) and wins two of three seeds against offline KD (\nSnineIuOffkd).

\begin{table}[H]
\centering
\small
\resizebox{\textwidth}{!}{\begin{tabular}{lc cccc ccc}\toprule
& & \multicolumn{4}{c}{Reports (UniRG-CXR)} & \multicolumn{3}{c}{VQA (MediX-R1)} \\\cmidrule(lr){3-6}\cmidrule(lr){7-9}
Method & Seeds & 1/RadCliQ & RaTE & GREEN & IU 1/RadCliQ & PMC-VQA & MedXpertQA & MMMU-H\&M \\
\midrule
\rowcolor{gray!12}VQA-trained student (Qwen3-VL-2B) & 3 & 0.570{\scriptsize$\pm$0.005} & 52.4{\scriptsize$\pm$0.2} & 21.9{\scriptsize$\pm$0.3} & 0.730{\scriptsize$\pm$0.003} & 48.3{\scriptsize$\pm$1.0} & 19.3{\scriptsize$\pm$1.3} & 44.9{\scriptsize$\pm$3.0} \\
\rowcolor{gray!12}Specialized teachers (UniRG-CXR-8B / MediX-R1-8B) & -- & 1.278 & 63.9 & 40.4 & 3.228 & 53.0 & 30.2 & 68.4 \\
\midrule
Offline KD~\cite{kim2016seqkd} & 3 & 0.784{\scriptsize$\pm$0.011} & 56.6{\scriptsize$\pm$0.1} & 27.8{\scriptsize$\pm$0.4} & 1.712{\scriptsize$\pm$0.268} & 45.9{\scriptsize$\pm$1.9} & 18.0{\scriptsize$\pm$0.3} & 42.4{\scriptsize$\pm$0.9} \\
OPD~\cite{tm2025opd,ma2026mopd} & 3 & 0.505{\scriptsize$\pm$0.008} & 57.4{\scriptsize$\pm$0.1} & 28.6{\scriptsize$\pm$2.8} & 0.595{\scriptsize$\pm$0.036} & 48.1{\scriptsize$\pm$2.3} & 17.2{\scriptsize$\pm$1.1} & 44.6{\scriptsize$\pm$2.4} \\
GKD~\cite{agarwal2024gkd} & 3 & 0.855{\scriptsize$\pm$0.022} & 58.1{\scriptsize$\pm$0.6} & 29.3{\scriptsize$\pm$0.2} & \textbf{1.962}{\scriptsize$\pm$0.022} & 47.2{\scriptsize$\pm$1.7} & 17.3{\scriptsize$\pm$1.4} & 44.4{\scriptsize$\pm$2.1} \\
CHORD~\cite{zhang2025chord} (fixed schedule) & 3 & 0.901{\scriptsize$\pm$0.024} & 58.2{\scriptsize$\pm$0.3} & 29.6{\scriptsize$\pm$1.5} & 1.724{\scriptsize$\pm$0.137} & 48.9{\scriptsize$\pm$0.7} & \textbf{20.6}{\scriptsize$\pm$0.6} & 43.9{\scriptsize$\pm$3.0} \\
Two-stage (offline KD $\rightarrow$ OPD) & 3 & 0.853{\scriptsize$\pm$0.036} & 58.0{\scriptsize$\pm$0.4} & 29.1{\scriptsize$\pm$1.4} & 1.935{\scriptsize$\pm$0.015} & 47.2{\scriptsize$\pm$0.7} & 18.7{\scriptsize$\pm$0.3} & 43.9{\scriptsize$\pm$1.2} \\
AdaOPD (ours) & 3 & \textbf{0.916}{\scriptsize$\pm$0.017} & \textbf{59.4}{\scriptsize$\pm$0.6} & \textbf{30.5}{\scriptsize$\pm$0.9} & 1.939{\scriptsize$\pm$0.001} & \textbf{49.8}{\scriptsize$\pm$0.8} & 19.9{\scriptsize$\pm$0.8} & \textbf{48.3}{\scriptsize$\pm$2.4} \\
\bottomrule
\end{tabular}
}
\caption{\textbf{A new teacher for a trained student.} The OPD student of \cref{tab:s2} (start) is trained further with the report teacher UniRG-CXR-8B added to its VQA teacher MediX-R1-8B, with the data and protocol of \cref{tab:s6}. Report columns measure the new skill and VQA columns the skill to keep; shaded rows are references.}
\label{tab:s9}
\end{table}

\section{Training Dynamics in Every Report Setting}
\label{app:dyn}
\begin{figure}[H]
\centering
\includegraphics[width=\textwidth]{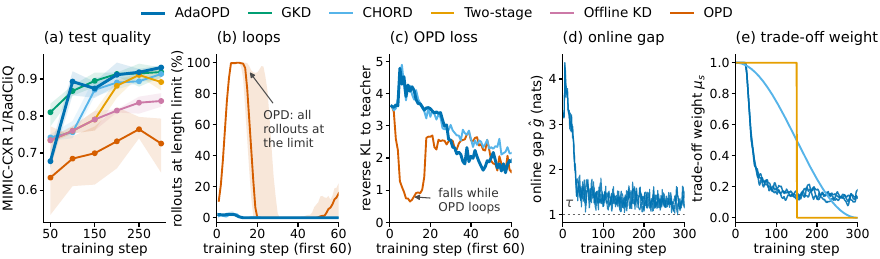}
\caption{\textbf{Training dynamics of report generation.} Training on MIMIC-CXR with three random seeds per method. Shaded bands show the range across seeds. \textbf{(a)} Mean 1/RadCliQ of greedily decoded reports. Two-stage training switches from offline KD to OPD at step 150. \textbf{(b--c)} During the first 60 steps, we track the fraction of rollouts that hit the length limit and the per-token reverse KL to the teacher.
During the early repetition loops, all OPD rollouts hit the length limit while reverse KL falls from \nRklStart{} to \nRklMin{} nats. \textbf{(d--e)} AdaOPD's online language-style gap $\hat g$ and trade-off
weight $\mu_s$ at each step for each seed. As the gap narrows, AdaOPD reduces the trade-off weight, which settles near \nMuLateSfive{}. Panel (e) also shows the CHORD and two-stage schedules.}
\label{fig:dyn}
\end{figure}

The single-teacher report-generation dynamics appear in \cref{fig:dyn}.

\begin{figure*}[h]
\centering
\includegraphics[width=\textwidth]{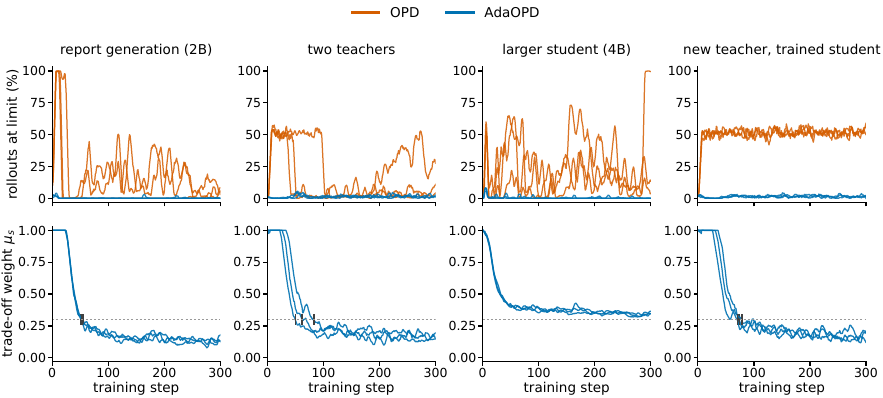}
\caption{\textbf{OPD and AdaOPD in every setting with the report teacher} (every seed). Top: share of the training rollouts that reach the length limit (5-step mean). Bottom: AdaOPD's trade-off weight $\mu_s$; ticks: first step with $\mu_s<0.3$. The trained student of the last column is the VQA student of \cref{tab:s2} (\cref{app:s9}).}
\label{fig:settings}
\end{figure*}

\cref{fig:settings} repeats \cref{fig:dyn}(b,e) for the four settings with the report teacher. OPD loops in each of them. With two teachers, half of each batch consists of report prompts, so a share of 50\% means that every report rollout runs to the length limit. OPD's rollouts do so for the whole run when the student was trained for VQA first. AdaOPD's trade-off weight comes down at a different step in each setting and, with the 4B student at $\tau=0$, stays near 0.35.

\cref{fig:loopex} prints in full one of OPD's training rollouts from these loops, sampled in the one-teacher setting while OPD's reverse KL is close to its minimum (\cref{fig:dyn}(c)): a short report, then the same two sentences up to the length limit.

\begin{figure}[H]
\centering
\begin{minipage}{0.9\textwidth}
\hrule height 0.5pt\vspace{6pt}
\small\raggedright
Findings: The lungs are hyperinflated. The cardiomediastinal and hilar contours are within normal limits. The lung fields are clear. There is no pneumothorax, fracture or dislocation. Limited assessment of the abdomen is unremarkable. There is no pleural effusion. The heart is normal. The mediastinal structures are normal. The lungs are clear. There is no pneumothorax. There is no evidence of pneumothorax. {\color{black!50}The lungs are clear. There is no pneumothorax. The lungs are clear. There is no pneumothorax. The lungs are clear. There is no pneumothorax. The lungs are clear. There is no pneumothorax. The lungs are clear. There is no pneumothorax. The lungs are clear. There is no pneumothorax. The lungs are clear. There is no pneumothorax. The lungs are clear. There is no pneumothorax. The lungs are clear. There is no pneumothorax. The lungs are clear. There is no pneumothorax. The lungs are clear. There is no pneumothorax. The lungs are clear. There is no pneumothorax. The lungs are clear. There is no pneumothorax. The lungs are clear. There is no pneumothorax. The lungs are clear. There is no pneumothorax. The lungs are clear. There is no pneumothorax. The lungs are clear. There is no pneumothorax. The lungs are clear. There is no pneumothorax. The lungs are clear. There is no pneumothorax. The lungs are clear. There is no pneumothorax. The lungs are clear. There is no pneumothorax. The lungs are clear. There is no pneumothorax. The lungs are clear. There is no pneumothorax. The lungs are clear. There is no pneumothorax. The lungs are clear. There is no pneumothorax. The lungs are clear. There is no pneumothorax. The lungs are clear. There is no pneumothorax. The lungs are clear. There is no pneumothorax. The lungs are clear. There is no pneumothorax. The lungs are clear. There is no pneumothorax. The lungs are clear. There is no pneumothorax. The lungs are clear. There is no pneumothor}\,{\footnotesize\itshape[512-token limit]}
\par\vspace{6pt}\hrule height 0.5pt
\end{minipage}
\caption{\textbf{A training rollout of OPD during the collapse}, printed in full: one of the 64 reports that the student samples at step 9 of an OPD run of \cref{fig:obs} (seed 42, temperature 1; the prompt is a MIMIC-CXR training study). The opening reads like a report. Then two sentences that it already contains repeat 31 times before the length limit cuts the next copy (gray: 413 of the 512 tokens). The example is chosen for illustration. Between steps \nLoopFrom{} and \nLoopTo{} of this run all 768 rollouts reach the limit, and 93\% of them end like this one, with one word sequence repeated at least three times over 40 words or more.}
\label{fig:loopex}
\end{figure}

\section{Med-R1's Modality Experts}
\label{app:s1}
Med-R1~\cite{lai2025medr1} post-trains one Qwen2-VL-2B~\cite{wang2024qwen2vl} model per imaging modality with GRPO on OmniMedVQA. We distill all eight experts back into the base Qwen2-VL-2B, each prompt scored by the expert of its modality: 500 steps of 128 sequences at learning rate $5{\cdot}10^{-6}$, response limit 512 tokens, four A40 GPUs per run. Three experts (CT, MRI, ultrasound) are far from the base model and five are close (\cref{tab:atlas}), so AdaOPD uses the three far experts' outputs for SFT. Their gap closes within a few steps: $\mu_s$ falls below 0.1 by step \nSoneMuLowLo--\nSoneMuLowHi{} and is 0 from step \nSoneMuZeroLo--\nSoneMuZeroHi{} on (three seeds), after which AdaOPD trains as OPD. On the held-out OmniMedVQA questions (accuracy over all questions, Med-R1's prompt) AdaOPD reaches \nSoneMmed{} after 500 steps (mean of three seeds), within the range of OPD's three seeds (\nSoneOpdLo--\nSoneOpdHi, mean \nSoneOpd) and above offline KD (mean \nSoneOffkd). Using those outputs for SFT during the first steps thus costs no accuracy beyond OPD's seed-to-seed spread. In this setting the seeds of OPD and AdaOPD change the sampling and initialization noise but not the data order.

\section{Fixed Schedules and the Gap Threshold}
\label{app:sched}
\noindent\textbf{CHORD with its authors' schedule.} Our CHORD baseline decays $\mu_s$ by a cosine from 1 to 0 over all 300 steps. CHORD's authors decay it from 0.9 to 0.05 over the first 200 steps and keep 0.05 afterwards~\cite{zhang2025chord}; we ran this schedule too, with the same teacher outputs and seeds (\cref{tab:ablation}). It ends at \nChordAuthLo, \nChordAuthMid{} and \nChordAuthHi{} on MIMIC-CXR (mean \nChordAuth, against \nSfiveMmed{} for AdaOPD and \nSfiveChord{} for the 300-step cosine). It is above AdaOPD on two seeds and far below it on the third, where \nChordAuthTruncMax{} of the greedy reports reach the length limit (at most \nChordAuthTruncRest{} on the other two), although at no training step do half of its rollouts reach it. Seed by seed, AdaOPD has \nChordAuthVerdict{} on MIMIC-CXR and \nChordAuthIuVerdict{} on IU X-ray (\nChordAuthIu{} against \nIuMmed). With an SFT weight of 0.05 after step 200 the student trains almost as OPD. As with the 50-step cosine, one seed in three collapses at test time.

\noindent\textbf{Moving a fixed schedule.} In the one-teacher setting the cosine over 100 steps ends level with AdaOPD (\cref{tab:ablation}). We moved it unchanged, with AdaOPD's SFT data, to the two-teacher setting (\cref{sec:res_mt}) and to the trained student given the report teacher (\cref{app:s9}), three seeds each. On MIMIC-CXR AdaOPD is ahead by $\nSsixCosD$ with two teachers (\nSsixCosVerdict; cosine \nSsixCos) and by $\nSnineCosD$ for the trained student (\nSnineCosVerdict; cosine \nSnineCos). On IU X-ray the differences are $\nSsixCosIuD$ (\nSsixCosIuVerdict) and $\nSnineCosIuD$ (\nSnineCosIuVerdict); on PMC-VQA, MedXpertQA and MMMU they are $\nSsixCosPmcD$, $\nSsixCosMxpD$ and $\nSsixCosMmmuD$ points with two teachers and $\nSnineCosPmcD$, $\nSnineCosMxpD$ and $\nSnineCosMmmuD$ for the trained student. On MIMIC-CXR the schedule that is level with AdaOPD in the one-teacher setting therefore falls behind it in both other settings, where AdaOPD is run unchanged; on IU X-ray it is level with two teachers and mixed across seeds for the trained student.

\noindent\textbf{How large a gap makes OPD loop.} With the report teacher, OPD loops when started from the base student ($\hat g=\nGapRRG$) and does not in the two-stage recipe, which starts it from offline KD's student after 150 steps ($\hat g=\nGapOffkd$). When OPD starts instead from offline KD's students after 50 and 100 steps ($\hat g=\nDoseGapFifty$ and \nDoseGapHundred; seed 42, 60 steps of OPD), its longest run of steps with at least half of the rollouts at the length limit is \nDoseLoopFifty{} and \nDoseLoopHundred, against \nDoseLoopBase{} over the first 60 steps from the base student. The loop shortens with the gap and is gone at \nDoseGapHundred{} nats, still above AdaOPD's default $\tau=1$. This is one seed and one teacher, so we read it as a trend, not as an estimate of a threshold.

\section{Starting from OPD's Collapsed Student}
\label{app:rescue}
We test whether AdaOPD repairs a student that OPD has already damaged, and whether it then matters that $\hat g$ counts only fresh tokens. We start from OPD's student at step 50 of the one-teacher setting (each seed; MIMIC-CXR 1/RadCliQ \nRescStart{}), whose samples mostly repeat earlier text (\nOpdFiftyRep{} of the tokens for seed 42, \cref{app:probe}). From it we train AdaOPD for 150 steps with a new optimizer and otherwise the settings of \cref{sec:setup}, once as defined and once with $\hat g$ measured over all tokens. The reference is OPD itself continued for the same 150 steps. Both comparisons and their decision rules were fixed before training.

\begin{figure*}[h]
\centering
\includegraphics[width=\textwidth]{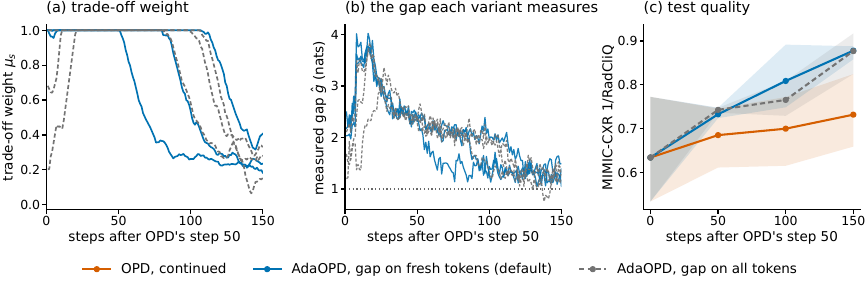}
\caption{\textbf{AdaOPD started from OPD's collapsed student} (report generation, 2B student; OPD's checkpoint at step 50 of each seed). (a) Trade-off weight $\mu_s$ and (b) the gap each version measures, fresh tokens (default) or all tokens, one line per seed; dotted: $\tau$. (c) Test quality at step 0 (OPD's checkpoint) and every 50 steps: seed mean and range, against OPD continued for the same steps.}
\label{fig:rescue}
\end{figure*}

With fresh tokens, $\mu_s$ starts at 1 on every seed (\cref{fig:rescue}(a)). Over all tokens it starts lower where the student repeats most ($\mu_s=\nRescAllMuOne$ at the first step for seeds 42/2/3), and SFT-dominated training ($\mu_s\ge0.9$) begins at step \nRescAllMuNine{} as the measured gap rises (\cref{fig:rescue}(b)). Both versions end far above OPD continued (\nRescFresh{} and \nRescAll{} against \nRescOpd; the default by $\nRescFreshOpdDLo$ to $\nRescFreshOpdDHi$ on the three seeds) and level with each other ($\nRescFreshAllD$; per seed $\nRescFreshAllDLo$ to $\nRescFreshAllDHi$). After these 150 steps the repaired student is where AdaOPD from the base student is after 150 steps on MIMIC-CXR (\nRescBase) and somewhat below it on IU X-ray (\nRescIuFresh{} against \nRescIuBase; all tokens \nRescIuAll), still above OPD continued there (\nRescIuOpd; for the default, \nRescIuVerdict). Counting only fresh tokens thus changes the first steps on a repeating student, not the result: repetition hides part of the gap at first, and the measurement catches up once SFT has started.

\section{Fixes of OPD}
\label{app:opdfix}
\cref{tab:ablation_more} lists simple changes to OPD that we tried on the one-teacher setting (seed 42 unless noted). None of them prevents the collapse. The loop is not a length bias of GRPO's per-sequence averaging~\cite{liu2025drgrpo}: with DAPO's token-level averaging~\cite{yu2025dapo}, which gives long rollouts more weight, it lasts \nDapoLoop{} steps instead of \nOpdLoop{} (seed 42, trained on L40 GPUs, so not in the table). A repetition penalty on OPD's rollouts does not help: with a penalty of 1.2 (1.05 is worse), most rollouts reach the length limit for \nRpLoop{} consecutive steps and no greedy report ends before it. Neither a lower learning rate ($10^{-6}$: most rollouts reach the limit for \nLrLoop{} consecutive steps, final 1/RadCliQ \nLrOpd) nor a KL penalty to the initial student (0.04: \nKlLoop{} steps, \nKlOpd) prevents the collapse.

\begin{table}[H]
\centering
\small
\resizebox{\linewidth}{!}{\begin{tabular}{llc c ccc c}\toprule
Variant & $\mu_s$ & Seeds & Loop & 1/RadCliQ & $\Delta$ & IU 1/RadCliQ & Trunc.\ (\%) \\
\midrule
AdaOPD ($\tau=1$) & measured & 3 & 0 & 0.931{\scriptsize$\pm$0.005} & -- & 1.950{\scriptsize$\pm$0.030} & 0.8{\scriptsize$\pm$0.9} \\
\midrule
OPD~\cite{tm2025opd,ma2026mopd} & 0 & 3 & 12--24 & 0.726{\scriptsize$\pm$0.074} & $-0.205${\scriptsize$\pm$0.070} & 1.749{\scriptsize$\pm$0.094} & 22.4{\scriptsize$\pm$18.3} \\
OPD + repetition penalty 1.2 & 0 & 1 & 171 & 0.316 & $-0.611$ & 0.331 & 100.0 \\
OPD, learning rate $10^{-6}$ & 0 & 1 & 42 & 0.774 & $-0.153$ & 1.808 & 10.5 \\
OPD + KL to the initial student & 0 & 1 & 22 & 0.823 & $-0.104$ & 1.974 & 4.1 \\
\bottomrule
\end{tabular}
}
\caption{\textbf{Fixes of OPD} (report generation, 2B student; Seeds: seeds per row). Loop and $\Delta$ as in \cref{tab:ablation}; Trunc.: greedy MIMIC-CXR reports at the length limit. The AdaOPD row is over the seeds of the other rows; a single-seed $\Delta$ is against AdaOPD with the same seed (42).}
\label{tab:ablation_more}
\end{table}

\section{Details of the Analysis}
\label{app:analysis}
This section gives in full the controls and ablations that \cref{sec:res_rrg,sec:analysis} summarize.

\noindent\textbf{Convergence and cost.} AdaOPD is within \nSpeedMmedMax{} of its final 1/RadCliQ after 100 of the 300 steps on every seed, as is GKD, while CHORD is still \nSpeedChordLo--\nSpeedChordHi{} below its final value (\cref{fig:dyn}(a)). AdaOPD shifts weight toward on-policy distillation as soon as the measured gap allows, around step 50 (\cref{fig:dyn}(d--e)). A run takes \nWallMmed{} hours on four A40 GPUs, against \nWallOpd{} for OPD, \nWallChord{} for CHORD and \nWallGkd{} for GKD, which needs the teacher's top-20 log-probabilities at every position.

\noindent\textbf{When does OPD loop?} OPD loops when the gap is large and stays large; a large gap at the start is not enough. Three controls separate the size of the gap from its persistence (one seed each unless noted). \emph{(a) Same task, a closer teacher.} We replace UniRG-CXR with QoQ-Med3-VL-8B~\cite{dai2025qoq}, a general clinical model at $\hat g=\nGapQoq$, and change nothing else. At most \nQoqMaxClip\% of any step's rollouts reach the length limit, against all of them between steps \nLoopFrom{} and \nLoopTo{} with UniRG-CXR. The student ends level with this teacher (1/RadCliQ \nQoqOpd{} against \nQoqTeacher), which is little above the initialization (\nBaseRcq; UniRG-CXR: \nUnirgTeacher): this closer teacher avoids the collapse but leaves little to learn. \emph{(b) A large gap that closes.} The CT, MRI and ultrasound experts of Med-R1~\cite{lai2025medr1} are as far from their own base model, Qwen2-VL-2B~\cite{wang2024qwen2vl}, as UniRG-CXR is from ours ($\hat g$ from \nGapSoneFarLo{} to \nGapSoneFarHi). Multi-teacher OPD from Med-R1's eight experts closes these gaps to at most \nGapSoneOpdHi{} within 100 steps and never loops (three seeds). At most \nSoneOpdMaxClip{} of a step's rollouts reach the length limit, and at step 100, \nRepSoneOpd{} of the tokens it samples on these experts' prompts repeat a 4-gram. With the report teacher, OPD's gap is still \nGapOpdHundred{} after 100 steps and \nGapOpdLast{} after 300, and \nRepOpdHundred{} of its sampled tokens complete a repeated 4-gram. \emph{(c) A smaller gap, same teacher.} Started from offline KD's student at $\hat g=\nDoseGapFifty$, OPD from the report teacher loops for \nDoseLoopFifty{} consecutive steps instead of \nDoseLoopBase, and from $\hat g=\nDoseGapHundred$ not at all (\cref{app:sched}). AdaOPD reads the same quantity during training: in (b) its trade-off weight falls below 0.1 by step \nSoneMuLowLo--\nSoneMuLowHi, after which it trains as OPD (\cref{app:s1}).

\noindent\textbf{Ablation: schedule of $\mu_s$.} The timing of SFT, more than its total weight, prevents the collapse. With $\mu_s$ fixed at AdaOPD's mean value (\nMuMeanSfive), the student still loops at the start, for \nConstmuLoop{} consecutive steps against \nOpdLoopRange{} for OPD and none for AdaOPD, before it recovers and ends level with AdaOPD. A decaying schedule has to specify the step at which SFT ends. CHORD's cosine over all 300 steps keeps imitating long after the gap has come down and ends lower (\nSfiveChord{} against \nSfiveMmed). A cosine over 100 steps ends level in this setting ($\Delta=\nCosHundredD$). Moved unchanged to the two-teacher setting and to the trained student, it leaves AdaOPD ahead by $\nSsixCosD$ and $\nSnineCosD$ (\cref{app:sched}). A cosine over 50 steps and the schedule of CHORD's authors are less reliable: with each of them, one seed in three collapses at test time (\nCosFiftyTruncMax\% and \nChordAuthTruncMax{} of that seed's reports at the length limit). The step at which AdaOPD's trade-off weight falls below 0.3 differs between seeds and settings: \nMuLowLo--\nMuLowHi{} here, \nSsixMuLow{} with two teachers and \nSnineMuLow{} for the trained student (\cref{fig:settings}).

\noindent\textbf{Ablation: signal behind $\mu_s$.} Measuring the gap over all tokens instead of fresh ones leaves the schedule and the mean result unchanged here, because AdaOPD's student never loops. The two differ on a student that already repeats. When training resumes from OPD's collapsed student, the fresh-token gap gives SFT-only updates from the first step on every seed, while the all-token gap starts lower where the student repeats most ($\mu_s=\nRescAllMuOne$ on the three seeds). Both versions recover (\nRescFresh{} and \nRescAll{} against \nRescOpd{} for OPD continued; \cref{app:rescue}). Replacing the gap with the reverse KL to the image-conditioned teacher adds the visual evidence back to the signal. AdaOPD then gives SFT more weight (mean $\mu_s$ of \nKlMuMean{} against \nMuMeanSfive) and is lower on IU X-ray on every seed. Rescaling $\tau$ to the KL's range ($\tau=\nKlmTau$) restores the mean SFT weight (\nKlmMuMean), but one seed's reports then loop (\nKlmTruncMax\% at the length limit).

\noindent\textbf{Ablation: smoothing and threshold.} Without the moving average, $\mu_s$ changes by \nNoemaJit{} per step instead of \nMmedJit{}, and the SFT contribution declines earlier ($\mu_s<0.3$ from step \nNoemaMuLow). The MIMIC-CXR mean is slightly higher ($\Delta=\nNoemaD$, from one seed) and the IU X-ray mean lower ($\nNoemaIuD$), with a larger spread over seeds. The threshold matters little between 0.5 and 1.5 nats: with $\tau=0.5$ AdaOPD keeps SFT active to the end, with $\tau=1.5$ it trains as OPD from step \nLoFifteenZero{} on, and neither loops. \cref{fig:tau} plots the trade-off weight, the loops during training and the final scores at every threshold of this setting.

\Needspace{24\baselineskip}
\section{GKD's Own Samples}
\label{app:gkd}
\begin{wrapfigure}{r}{0.45\textwidth}
\centering
\includegraphics[width=\linewidth]{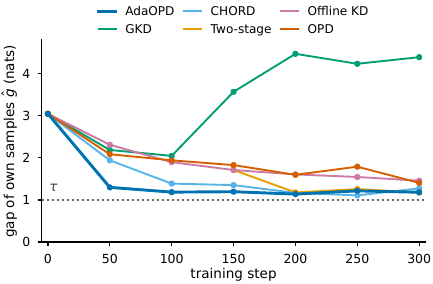}
\caption{\textbf{Language gap of each method's own samples along training} (report generation, seed 42; probe of \cref{app:probe} on 128 training prompts at temperature 1, every 50 steps; the two-stage recipe from its switch to OPD at step 150). OPD's gap stays above $\tau$, GKD's samples drift away from the teacher after step 100, CHORD's gap comes down more slowly than AdaOPD's, and AdaOPD's stays close to $\tau$ from step 50 on.}
\label{fig:gaptraj}
\end{wrapfigure}
GKD does not loop with the report teacher, but its own samples move away from the teacher. On GKD's greedy responses the gap stays between \nGkdGreedyLo{} and \nGkdGreedyHi{} throughout training, as AdaOPD's does. On its samples at temperature 1, the responses GKD trains on, the gap rises from \nGkdGapEarly{} at step 100 to \nGkdGapLateLo--\nGkdGapLateHi{} at steps 200 to 300 (\cref{fig:gaptraj}). At step 300, \nGkdUnfinLate{} of these samples reach the length limit, yet at most \nGkdRepLate{} of their tokens repeat: the text is long and unlikely under the teacher, not a loop, and greedy evaluation does not show it. AdaOPD's samples stay between \nGapMmedLo{} and \nGapMmedHi{} from step 50 to 300, and at least \nMmedFinMin{} of them end (probes every 50 steps, seed 42). With the close VQA teacher, the gap of GKD's samples stays as small as OPD's (\nGkdSTwoGap{} against \nOpdSTwoGap{} at step 300), but \nGkdSTwoUnfin{} of them still reach the length limit (OPD: \nOpdSTwoUnfin). What GKD's own samples lose in both settings is the end of the response, and with the far teacher also its wording.

\end{document}